\documentclass[10pt,twocolumn,letterpaper]{article}
\usepackage[]{cvpr}
\usepackage{graphicx}
\usepackage{amsmath,amssymb}
\usepackage{booktabs}
\usepackage{multirow}
\usepackage{makecell}
\usepackage[table]{xcolor}
\usepackage{color, colortbl}
\usepackage[accsupp]{axessibility}
\definecolor{cvprblue}{rgb}{0.21,0.49,0.74}
\usepackage[pagebackref,breaklinks,colorlinks,allcolors=cvprblue]{hyperref}
\newcommand{\tabcite}[1]{\cite{#1}}
\usepackage{xspace}
\newcommand{\method}{\textbf{\textsc{Stamp}}\xspace}
\newcommand{\methodfull}{STate-aware Adaptive task synthesis for Multimodal Planning\xspace}

\def\confName{CVPR}
\def\confYear{2027}

\title{State-Aware Adaptive Task Synthesis for Goal-Oriented Multimodal Planning}

 \author{
  Barry Menglong Yao$^{\spadesuit}$ \quad
  Zaishuo Xia$^{\spadesuit}$ \quad
  Dechen Gao$^{\spadesuit}$ \quad
  Gang Cheng$^{\heartsuit}$ \quad
  Lifu Huang$^{\spadesuit}$ \\
  $^{\spadesuit}$UC Davis \quad
  $^{\heartsuit}$Independent Researcher \\
  \texttt{\{bmyao,zsxia,dcgao,lfuhuang\}@ucdavis.edu} \\
  \texttt{\{withchenggang\}@gmail.com} 
}

\begin{document}
\maketitle
\begin{abstract}
Goal-oriented multimodal planning aims to predict actions that carry the world from its current state to a desired goal state, where states and actions are represented as video, images or text. However, continuously improving such planners remains challenging: existing approaches rely on either costly simulation environments that suffer from sim-to-real gaps or fixed annotated video datasets that cannot adapt to a planner's evolving weaknesses. We propose \method, a two-stage proposer-planner co-evolution framework that adaptively synthesizes training tasks to address these limitations. In Stage~1, we optimize the proposer's task distribution using two complementary rewards: a \textbf{difficulty-anchor reward} that prioritizes feasible tasks near the planner's current capability, and a state-aware reward that identifies tasks whose difficulty stems from insufficient understanding of the underlying world state. In Stage~2, we sample targeted tasks from the adapted distribution and train the planner using a \textbf{Thought-Action-State} format that explicitly models action reasoning and state transitions. By alternating these stages, \method progressively adapts its training distribution to the planner's evolving capabilities. We evaluate \method on five datasets spanning three domains: video-based goal-oriented planning, visual puzzle solving, and embodied robot manipulation. Without directly training the planner on annotated benchmark videos, \method consistently outperforms untargeted task synthesis and achieves competitive or superior performance against strong baselines. Ablation studies further demonstrate the contributions of the proposed components and the benefits of iterative co-evolution. These results establish adaptive, state-aware task synthesis as a promising direction for continually improving multimodal planning beyond fixed annotated training datasets.

\end{abstract}



\section{Introduction}
\label{sec:intro}

\begin{figure*}[t]
\centering
\includegraphics[width=0.86\textwidth]{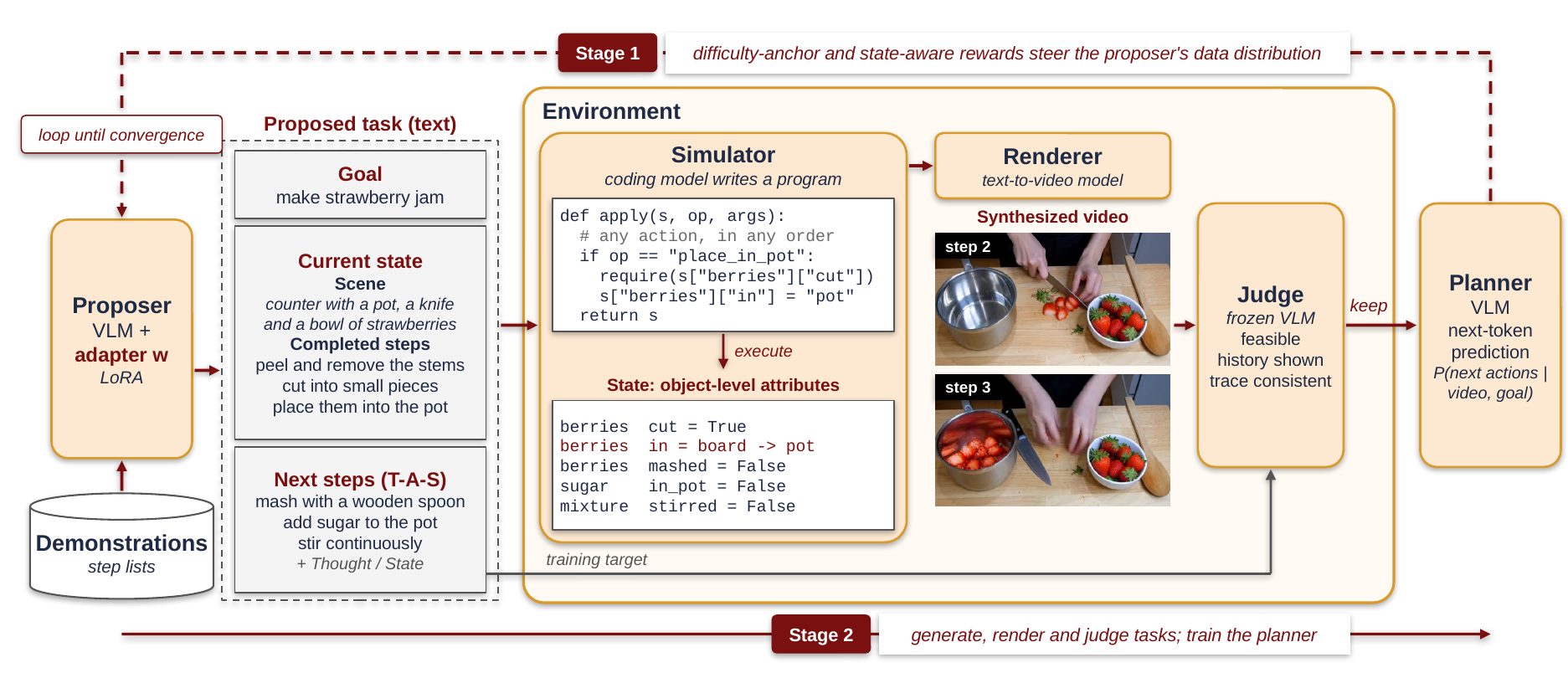}
\vspace{-5.3mm}
\caption{\method framework. Stage~1 (Adaptive Task Synthesis): A vision-language proposer with trainable adapter $w$ generates tasks from demonstrations. An environment simulates state transitions and renders visual observations. Two complementary rewards—difficulty-anchor and state-aware—guide RL optimization of $w$ toward the planner's evolving weaknesses. Stage~2 (State-Aware Planner Training): The environment validates sampled tasks, which are used to train the planner through next-token prediction of Thought-Action-State traces. The two stages alternate, enabling the proposer and planner to co-evolve.}
\label{fig:pipeline}
\vspace{-4mm}
\end{figure*}

Goal-oriented multimodal planning aims to predict a sequence of actions that transforms the current world state to a desired goal state~\cite{islam2024vidassist,qi2024multiscript}. For example, in the visual planning for assistance (VPA) task~\cite{patel2023vlamp} (Figure~\ref{fig:pipeline}), given the goal of ``make strawberry jam'' and a video showing strawberries that have been cut and placed into a pot, a planner should predict the subsequent actions: \emph{mash the strawberries} $\rightarrow$ \emph{add sugar to the pot} $\rightarrow$ \emph{stir the mixture}. Although states and actions can be represented through videos, images, or text (Figure~\ref{fig:examples} in the appendix), the underlying challenge is shared across video-based procedural planning~\cite{chen2025worldprediction,patel2023vlamp}, visual puzzle solving~\cite{wang2026visgym} and embodied robot manipulation~\cite{mees2022calvin}: the planner has to accurately understand the current environment state and where the task stands, then reason about which actions can achieve the target goal.

Continuously improving such multimodal planners remains challenging. Existing approaches primarily rely on simulation environments or fixed annotated datasets, both of which have important limitations. 
Simulation-based training, widely adopted in embodied planning~\cite{puig2018virtualhome,savva2019habitat,shridhar2020alfred,mees2022calvin,huang2022language}, requires substantial effort to construct realistic environments, often covers limited scenarios, and suffers from sim-to-real gaps~\cite{tobin2017domain}. Alternatively, procedural and video-based planners commonly learn from annotated real-world videos~\cite{chang2020procedure,zhao2022p3iv,wang2023pdpp,niu2024schema,patel2023vlamp,videoplan2025,chen2025vlwm,islam2024vidassist}, which are expensive to collect and inherently limited in coverage. For example, COIN~\cite{tang2019coin} contains 11,827 videos spanning 180 tasks. More importantly, fixed training distributions cannot adapt to a planner's evolving weaknesses as its capabilities improve. While synthetic task generation offers a promising alternative, generating more tasks indiscriminately does not necessarily produce useful training experiences: tasks may be trivial, excessively difficult, or unrelated to the planner's actual deficiencies. In multimodal planning, task difficulty may arise either from insufficient knowledge of which actions to take or from an inability to accurately infer the current state from observations. This distinction motivates a fundamental question: \emph{How can we adaptively synthesize feasible and informative tasks that target a multimodal planner's evolving weaknesses, particularly those associated with state understanding?}


To address this challenge, we introduce \methodfull (\method), a two-stage proposer-planner co-evolution framework that continually adapts synthetic training tasks to the planner's current capabilities (Figure~\ref{fig:pipeline}). In \textbf{Stage 1}, a task proposer is optimized through reinforcement learning using two complementary rewards derived from the current planner. The \emph{difficulty-anchor reward} prioritizes feasible tasks of intermediate difficulty, avoiding tasks that are either trivial or beyond the planner's current capability. The \emph{state-aware reward} further identifies tasks for which providing privileged state information substantially improves the planner's predictions, thereby targeting difficulties associated with incomplete state understanding rather than general planning difficulty alone. In \textbf{Stage 2}, the proposer generates targeted tasks that are rendered into multimodal observations and filtered for validity and consistency. The planner is then trained using a \emph{Thought-Action-State} format that jointly describes the reasoning behind each action, the action itself, and its expected effects on the environment state. By alternating these two stages, \method creates an adaptive learning loop in which the proposer generates training experiences informed by the planner's evolving weaknesses, while the planner progressively learns from these targeted experiences.


We evaluate \method on five datasets across three planning domains: video-based goal-oriented planning, visual puzzle solving, and embodied robot manipulation, using Qwen3.5-9B and Qwen3.8-27B as the planner backbones. Without directly training the planners on annotated benchmark videos, \method consistently outperforms untargeted task synthesis (i.e., the same proposer without training), 
by 6.3 points on average for Qwen3.5-9B and 6.8 points for Qwen3.8-27B. 
On WorldPrediction~\cite{chen2025worldprediction}, \method improves Qwen3.5-9B accuracy from 46.7\% to 62.2\% on the WM subset, surpassing the reported closed-source baselines. On VisGym~\cite{wang2026visgym}, it achieves 29.8\% success on easy episodes, outperforming the reported GPT-5 baseline (26.4\%). On CALVIN~\cite{mees2022calvin}, a pretrained policy guided by the \method-trained Qwen3.8-27B planner completes an average of 3.11 consecutive tasks, compared with 1.07 using the base planner. Ablation studies demonstrate the benefits of difficulty-aware and state-aware task selection, while successive co-evolution rounds further improve longer-horizon planning, increasing three-step and four-step success rates from 14.1\% to 20.9\% and from 6.5\% to 15.2\%, respectively.


Our contributions are threefold:
\begin{itemize}
\item We propose \method, a two-stage proposer-planner co-evolution framework that adaptively synthesizes multimodal planning tasks to address a planner's evolving weaknesses, reducing reliance on fixed annotated training datasets.
\item We develop a state-aware adaptive task synthesis strategy that combines difficulty-based task selection with privileged-state feedback, together with Thought-Action-State supervision to encourage reasoning about action-induced state transitions.
\item We demonstrate the effectiveness of STAMP across five datasets and three planning domains, showing consistent improvements over untargeted synthesis, competitive performance against strong baselines, and additional gains in longer-horizon planning through iterative co-evolution.

\end{itemize}

\section{Method}
\label{sec:method}




\subsection{Problem Formulation and Overview}
\label{sec:overview}
We represent a procedural task as $t=(s_0,\ a_{1..k},\ s_k,\ a_{k+1..k+T},\ g)$, where $s_0$ is the initial state, $a_{1:k}$ denotes the $k$ completed actions leading to the current state $s_k$, and $a_{k+1:k+T}$ denotes the next $T$ actions required to reach the goal $g$. The planner observes multimodal inputs $o_{0:k}$ corresponding to the states encountered so far (or only $o_k$ in some domains), together with the goal $g$, and predicts the subsequent action sequence $a_{k+1:k+T}$.

\method (Figure~\ref{fig:pipeline}) is a two-stage proposer-planner co-evolution framework consisting of three components. The \emph{proposer} is a vision-language model equipped with a trainable LoRA adapter $w$ that generates candidate planning tasks. The \emph{environment} constructs multimodal observations from these tasks and evaluates their validity (Section~\ref{sec:environment}). The \emph{planner} is a vision-language model trained to predict goal-directed actions from the observations. To encourage explicit reasoning about state transitions, each future action is represented as a Thought-Action-State (T-A-S) triple: \emph{Thought} explains the rationale for an action, \emph{Action} specifies the next step, and \emph{State} describes the expected world state after executing that action. The planner is trained to generate these traces, while evaluation considers only the predicted actions (Appendix~\ref{app:examples}). \method alternates between two stages. In Stage 1, the planner is frozen while the proposer is optimized using reinforcement learning to generate feasible tasks that target the planner's current weaknesses (Section~\ref{sec:proposer}). In Stage 2, the proposer is frozen while the planner is trained on validated tasks sampled from the adapted distribution (Section~\ref{sec:sft}). The updated planner then provides feedback for the next synthesis round, enabling the training distribution to evolve with its capabilities.

\subsection{Environment}
\label{sec:environment}
The environment consists of three components: a simulator that constructs or tracks task states, a renderer that produces multimodal observations, and a judge that assesses task validity. Their implementations vary across domains, as detailed in Appendix Table~\ref{tab:instantiation}.

\vspace{-3mm}
\paragraph{Simulator.}

Given a proposed task $t$, the simulator constructs its state trajectory by applying actions to the initial state. For executable environments, the simulator (i.e., a coding VLM) can generate a task-specific transition program $\phi_t$ that represents object-level attributes, action preconditions, and state changes. The resulting trajectory is
\begin{equation}
\small
\label{eq:simulator}
\phi_t=\mathrm{coder}(t),\qquad s_i=\phi_t(s_{i-1},a_i),\ \ i=1,\dots,k{+}T,
\end{equation}
The program tracks the effects of completed and future actions, reports any violations of action preconditions, and is subsequently verified by the judge (Eq.~\ref{eq:judge_prog}).

\vspace{-3mm}
\paragraph{Renderer.}
The renderer $\mathcal{R}$ transforms the trajectory up to the current state into multimodal observations:
\begin{equation}
\label{eq:renderer}
o_{0..k}=\mathcal{R}(s_0,a_1,s_1,\dots,a_k,s_k);
\end{equation}
Depending on the domain, rendering is performed by an image or video generation model, a rendering program written by the coding VLM, or a graphics engine.

\vspace{-3mm}
\paragraph{Judge.}
\label{sec:judges}
The judge evaluates task validity along four dimensions~\cite{pu2026survive}: dynamics correctness, next-step feasibility, history consistency, and trace consistency. These assessments guide proposer optimization in Stage 1 and filter synthesized tasks in Stage 2.

\emph{Dynamics correctness.} When executable state transitions are available, the judge verifies whether each action $a_i$ is applicable to state $s_{i-1}$ and produces the specified successor state $s_i$. Let $v_i\in\{0,1\}$ denote the validity of transition $i$. A task is dynamically valid only if all transitions are valid and the final state satisfies the goal:
\begin{equation}
\label{eq:judge_prog}
J_{\mathrm{prog}}(t) = \mathbf{1}[s_{k+T}\ \text{reaches}\ g]\,\textstyle\prod_{i=1}^{k+T} v_i.
\end{equation}

The other three scores are read from the observations: A vision-language judge evaluates the generated observations and relevant task descriptions through three yes/no questions. Given a question $q$, the affirmative probability is computed from the normalized next-token logits for tokens ``Yes'' and ``No'':
\begin{equation}
\label{eq:judge}
P(q\mid o_{0..k},\cdot) = \frac{\exp \ell_{\mathrm{Yes}}}{\exp \ell_{\mathrm{Yes}} + \exp \ell_{\mathrm{No}}}.
\end{equation}

Based on Eq.~\ref{eq:judge}, we define the three scores as follows. \emph{Next-step feasibility} $P_{\mathrm{feas}}=P(q_{\mathrm{feas}}\mid o_{0..k},a_{k+1..k+T},g)$ measures whether the proposed future actions are plausible given the observed state and can achieve the specified goal. \emph{History consistency} $P_{\mathrm{hist}}=P(q_{\mathrm{hist}}\mid o_{0..k},a_{1..k})$ measures whether the observations faithfully represent the completed actions in the correct order. \emph{Trace consistency} $P_{\mathrm{trace}}=P(q_{\mathrm{trace}}\mid o_{0..k},a_{k+1..k+T})$ assesses whether the generated reasoning and predicted state transitions are consistent with the proposed task.


\textbf{Feasibility Reward (Stage~1).} These assessments are combined into a feasibility reward:
\begin{equation}
\label{eq:judge_reward}
r_{\mathrm{feas}} = J_{\mathrm{prog}}(t)\,\big(P_{\mathrm{feas}} + P_{\mathrm{hist}} + P_{\mathrm{trace}} + \lambda\,c_{\mathrm{fmt}}\big),
\end{equation}
where $c_{\mathrm{fmt}}\in[0,1]$ measures compliance with the required task format (the requested numbers of next and completed steps, and short step phrases). 


\textbf{Data Filtering (Stage~2).} Let $J_{\mathrm{fmt}}(t)\in\{0,1\}$ indicate whether a task satisfies the required structure and contains a complete T-A-S trace. A task is used for training only if $J_{\mathrm{fmt}}(t)=1$ and all four scores pass, with fixed thresholds $\tau_x$ (values in Appendix~\ref{app:setup}):
\begin{equation}
\small
\label{eq:judge_filter}
\mathrm{keep}(t) = J_{\mathrm{fmt}}(t)\,J_{\mathrm{prog}}(t)\!\!\prod_{x\in\{\mathrm{feas},\mathrm{hist},\mathrm{trace}\}}\!\!\mathbf{1}[P_x\ge\tau_x].
\end{equation}


\subsection{Stage 1: Steering the Data Distribution}
\label{sec:proposer}
The proposer defines a distribution $\pi_w(t\mid e)$ over candidate tasks, where $e$ contains a set of in-context demonstrations and $w$ denotes the trainable LoRA adapter. Given the current planner, Stage 1 optimizes the proposer to generate tasks that are both learnable and informative using GRPO~\cite{shao2024deepseekmath}:
\begin{equation}
\label{eq:steer}
\max_{w}\ \mathbb{E}_{e}\,\mathbb{E}_{t\sim\pi_w(\cdot\mid e)}\big[\,r(t)\,\big].
\end{equation}
The reward $r(t)$ combines two complementary targeting objectives, difficulty-anchor and state-aware, which evaluate proposed tasks based on the current planner's performance, together with regularization terms that encourage task feasibility, diversity, and format compliance.



\vspace{-3mm}
\paragraph{Planner-based task evaluation.} To assess how challenging a proposed task is for the current planner, let $y$ denote the target Thought-Action-State (T-A-S) trace of its future actions. Given multimodal observations $o_{0:k}$ and goal $g$, we compute the planner's negative log-likelihood:
\begin{equation}
\label{eq:task_nll}
\mathcal{L}(y\mid o_{0..k},g) = -\textstyle\sum_{i}\log P_\theta(y_i\mid o_{0..k},g,y_{<i}).
\end{equation}
The loss is averaged over selected key tokens of the T-A-S trace (Appendix~\ref{app:setup}), yielding a likelihood-based score $p=\exp(-\mathcal{L})$, which provides a common basis for the two targeting rewards.

\vspace{-3mm}
\paragraph{Difficulty-anchor reward.} Tasks that are already easy provide limited learning opportunities, whereas excessively difficult tasks may offer weak or unreliable supervision. We therefore prioritize tasks of intermediate difficulty, 
at the edge of the planner's ability: $r_{\mathrm{diff}} = f(p)$, with the flat-top function 
\begin{equation}
\label{eq:flat_top}
f(x) = \max\Big(0,\ 1-\tfrac{1}{\delta}\max\big(0,\ \ell-x,\ x-h\big)\Big),
\end{equation}
which assigns maximal reward 1 when $x$ lies in a band $[\ell,h]$ and decreases linearly to zero over a margin $\delta$ (details are included in Appendix~\ref{app:setup}). Since the difficulty score depends on the current planner, the reward adaptively shifts toward new challenges as the planner improves.

\vspace{-3mm}
\paragraph{State-aware reward.} General task difficulty alone does not reveal why a planner struggles. A task may be difficult because the planner lacks procedural knowledge, or because it fails to infer the current state from multimodal observations. To target the latter, we evaluate the planner with additional privileged state information $s$, consisting of the completed-action history or current state description. The corresponding likelihood-based score is $p_s=\exp[-\mathcal L(y\mid o_{0:k},g,s)]$. We measure the benefit of privileged state information as $\Delta=\max(0,\ p_s-p)$. A larger $\Delta$ indicates that the planner's prediction improves substantially when explicit state information is available, suggesting that the task may expose a state-understanding weakness. Rather than directly maximizing this gap, which could overemphasize extreme or unreliable tasks, we convert $\Delta$ into its percentile rank $u\in[0,1]$ within the training batch and apply the flat-top function:
\begin{equation}
\label{eq:state_reward}
r_{\mathrm{state}} = \mathbf{1}[\Delta{>}0]\,f(u).
\end{equation}



\vspace{-3mm}
\paragraph{Regularization rewards.} We also introduce additional terms to promote valid and diverse task generation. The \emph{feasibility reward} $r_{\mathrm{feas}}$ (Eq. 5) encourages executable, goal-consistent, and well-formed tasks. The \emph{novelty reward} $r_{\mathrm{nov}}$ discourages similarity to in-context demonstrations and other tasks generated in the same batch. A \emph{duplicate penalty} removes the novelty reward of any task whose action sequence exactly duplicates an earlier task in the same batch. The \emph{format reward} $r_{\mathrm{fmt}}(t)\in\{0,1\}$ is 1 if the task follows the required output format and 0 otherwise.

The reward is the weighted sum of the terms, gated by the format reward (settings in Appendix~\ref{app:setup}):
\begin{equation}
\label{eq:reward}
r(t) = r_{\mathrm{fmt}}\,\big(w_d\,r_{\mathrm{diff}} + w_s\,r_{\mathrm{state}} + w_f\,r_{\mathrm{feas}} + w_n\,r_{\mathrm{nov}}\big).
\end{equation}






\subsection{Stage 2: Training a State-Aware Planner}
\label{sec:sft}
\paragraph{Targeted data generation.} After optimizing the proposer, we sample tasks from the adapted distribution $t\sim\pi_w(\cdot\mid e)$. The environment constructs their state trajectories, renders multimodal observations, and filters invalid or inconsistent examples. The accepted tasks form the synthesized training set $\mathcal D_w$.

\vspace{-3mm}
\paragraph{Thought-Action-State supervision.} Each training example pairs observations of the current task state and a goal with a T-A-S trace describing the future actions. Unlike supervision based solely on action sequences, T-A-S explicitly includes the rationale for each action and its expected effects on the world state. This encourages the planner to reason about action-dependent state transitions while pursuing the specified goal.


\vspace{-3mm}
\paragraph{Objective.} The planner $P_\theta$ is fine-tuned through next-token prediction of the complete T-A-S trace:
\begin{equation}
\small
\label{eq:solver_loss}
\mathcal{L}_{\mathrm{planner}}(\theta) = -\,\mathbb{E}_{(o_{0..k},g,y)\sim\mathcal{D}_w} \textstyle\sum_{i}\log P_\theta(y_i\mid o_{0..k},g,y_{<i}),
\end{equation}
where the loss is computed over all target tokens.


\vspace{-3mm}
\paragraph{Iterative co-evolution.} The two stages alternate across training rounds. At round $r$, the proposer is optimized against the frozen planner from round $r-1$, generating tasks that target its current weaknesses. The planner then continues training from its previous checkpoint using newly accepted tasks together with replayed examples from earlier rounds. This alternating process allows the training distribution to adapt as the planner's capabilities evolve, supporting continual improvement in goal-oriented multimodal planning.

\section{Experiments}
\label{sec:experiment}
We answer three research questions. \textbf{(RQ1)} Does \method surpass strong baselines without training on annotated data (Section~\ref{sec:main})? \textbf{(RQ2)} Does \method outperform untargeted synthesis, the same pipeline with an untrained proposer, and what does stage~1 change in the data (Section~\ref{sec:untargeted})? \textbf{(RQ3)} Which components contribute, and how does the planner scale with data and co-evolution rounds (Section~\ref{sec:discussion})?

\begin{table}[t]
\centering
\small
\setlength{\tabcolsep}{3pt}
\begin{tabular}{l c cc}
\toprule
\textbf{Method} & \textbf{\makecell{Trained on\\Official Data}} & \textbf{WM} & \textbf{PP} \\
\midrule
OEPP-MLP & Yes & -- & 36.8 \\
OEPP-Transformer & Yes & -- & 34.2 \\
OEPP-PDPP & Yes & -- & 34.4 \\
\midrule
InternVL2.5-26B & No & 30.2 & 30.0 \\
DeepSeek-R1-32B (distilled)$^\dagger$ & No & 50.8 & 28.4 \\
Llama-3.3-70B$^\dagger$ & No & 52.2 & 35.1 \\
Qwen2.5-VL-72B & No & 57.0 & 36.7 \\
Llama-4-Scout-109B$^\dagger$ & No & 52.7 & 32.8 \\
Llama-4-Maverick-400B$^\dagger$ & No & 53.6 & 34.7 \\
\midrule
Gemini-2.0$^\dagger$ & No & 55.6 & 33.5 \\
GPT-4o$^\dagger$ & No & 52.0 & 33.7 \\
Claude-3.5-Sonnet$^\dagger$ & No & 53.3 & 38.1 \\
\midrule
Qwen3.5-9B (Base) & No & 46.7 & 41.4 \\
Qwen3.5-9B untargeted synthesis & No & 55.8 & 39.5\\
Qwen3.5-9B w/ \method & No & \textbf{62.2} & \underline{42.5} \\
\midrule
Qwen3.8-27B (Base) & No & 51.3 & 36.8 \\
Qwen3.8-27B untargeted synthesis & No & 57.3 & 40.4 \\
Qwen3.8-27B w/ \method & No & \underline{60.6} & \textbf{42.8} \\
\bottomrule
\end{tabular}
\caption{Comparison on WorldPrediction~\citep{chen2025worldprediction}: multiple-choice accuracy (\%) on the WM and PP subsets. ``Untargeted synthesis'': the same pipeline without the trained adapter. Prior-work numbers are from \citet{chen2025worldprediction}; $^\dagger$Socratic LLMs answer from Qwen2.5-VL-72B captions; ``--'': not applicable. Best in bold, second underlined.}
\label{tab:worldprediction_main}
\end{table}

\subsection{Setup}
\label{sec:setup}
\paragraph{Tasks and datasets.}
\label{sec:task}
We evaluate four types of goal-oriented planning on five datasets. In VPA~\cite{patel2023vlamp}, given the current state as a video of a procedure in progress and the goal as text, the planner predicts the next $T\in\{3,4\}$ actions on COIN~\cite{tang2019coin} and CrossTask~\cite{zhukov2019crosstask}. In WorldPrediction~\cite{chen2025worldprediction}, the states are images and the actions are video clips: the WM (world modeling) subset asks for the single action among four candidate clips, and the procedural-planning (PP) subset for the order of 3 to 10 action clips among four candidate orderings. In VisGym~\cite{wang2026visgym}, given the task instruction as text and the current state as an image, the planner predicts one action per turn; the environment then returns the next image and text feedback, until the task is solved or the step budget is reached. In CALVIN~\cite{mees2022calvin} (D$\rightarrow$D, goal-directed five-task chains), given the initial tabletop frame, one frame after each completed step and the goal state as an image and a text description, the planner predicts the next $T\in\{1,\dots,4\}$ high-level steps as language instructions; in closed loop, a pretrained FLOWER policy~\cite{reuss2025flower} converts each step into low-level robot actions. Figure~\ref{fig:examples} in Appendix~\ref{app:examples} shows an example of each task.

\paragraph{Models and environments.}
\label{sec:env}
The proposer is Qwen3.5-9B~\cite{bai2025qwen25vl} with a LoRA adapter, the judge is a frozen Qwen3.5-9B VLM, and the simulators are frozen Qwen3.5-9B/Qwen3.8-27B VLMs. The planners, Qwen3.5-9B and Qwen3.8-27B, are fine-tuned with LoRA. The renderer depends on the environment: the image model FLUX.2 [klein] for WorldPrediction, the text-to-video model MiniMax-H3~\cite{minimax2026h3} for VPA, a board renderer written by the coding model Qwen3.8-27B for the VisGym puzzles, and the benchmark's simulator for CALVIN. Appendix~\ref{app:setup} gives the full setup.

\paragraph{Metrics and baselines.}
WorldPrediction is scored by multiple-choice accuracy and VisGym by the episode success rate. For VPA and CALVIN we report the three metrics of VLaMP~\cite{patel2023vlamp}: success rate (SR), which is 1 only if every predicted step matches the ground truth at its position; mean accuracy (mAcc), the fraction of matching positions; and mean intersection-over-union (mIoU) of the predicted and the ground-truth step sets. For VPA, each free-text step is first mapped to the nearest label of the dataset's step vocabulary with Nemotron-3-Embed-8B~\cite{nvidia2026nemotronembed}. For CALVIN we also report two closed-loop scores, with the FLOWER policy executing the planner's steps: the number of steps completed in a row (Avg.\ Len) and the share of the goal state's object attributes that are reached, such as the drawer being open (Goal Attr.; Appendix~\ref{app:calvin_closed_loop}). We compare with zero- and few-shot baselines and with baselines trained on the training data of each dataset (Appendix~\ref{app:setup}). We also compare with untargeted synthesis, the same pipeline with an untrained proposer, and with Base, the same backbone untrained.

\begin{table*}[t]
\begin{minipage}[t]{0.49\textwidth}
\vspace{0pt}
\small
\centering
{
\setlength{\tabcolsep}{4pt}
\renewcommand{\arraystretch}{0.94}
\resizebox{\linewidth}{!}{%
\begin{tabular}{l c ccc ccc}
\toprule
\multirow{2}{*}{\textbf{Method}} & \multirow{2}{*}{\textbf{\makecell{Trained on\\Official Data}}} & \multicolumn{3}{c}{\textbf{T=3}} & \multicolumn{3}{c}{\textbf{T=4}} \\
\cmidrule(lr){3-5} \cmidrule(lr){6-8}
 & & \textbf{SR} & \textbf{mAcc} & \textbf{mIoU} & \textbf{SR} & \textbf{mAcc} & \textbf{mIoU} \\
\midrule
Most Probable & Yes & 1.6 & 4.3 & 6.8 & 1.6 & 8.2 & 15.3 \\
Most Probable w/ goal & Yes & 10.9 & 18.0 & 24.9 & 9.1 & 16.3 & 32.2 \\
DDN\tabcite{chang2020procedure} & Yes & 10.1 & 22.3 & 32.2 & 7.0 & 21.0 & 37.3 \\
VLaMP\tabcite{patel2023vlamp} & Yes & \underline{18.3} & 39.2 & 56.6 & 9.0 & \underline{35.2} & 54.2 \\
\midrule
LLM Baseline\tabcite{touvron2023llama} & No & 10.2 & 36.6 & 50.8 & 6.1 & 30.5 & 51.5 \\
LLM Agent Baseline\tabcite{huang2022language} & No & 11.1 & \textbf{40.6} & 52.8 & 6.8 & 33.5 & 53.5 \\
VidAssist\tabcite{islam2024vidassist} & No & 15.3 & 38.0 & 56.9 & 6.1 & 30.6 & 57.0 \\
\midrule
Qwen3.5-9B (Base) & No & 12.9 & 33.0 & 61.5 & 9.4 & 31.5 & \underline{67.5} \\
Qwen3.5-9B untargeted synthesis & No & 14.1 & 35.8 & 61.7 & 9.2 & 33.0 & 66.4 \\
Qwen3.5-9B w/ \method & No & 18.2 & 38.3 & \underline{63.9} & \underline{12.4} & 33.9 & 65.6 \\
\midrule
Qwen3.8-27B (Base) & No & 15.5 & 34.4 & 62.0 & 11.7 & 33.7 & \textbf{67.8} \\
Qwen3.8-27B untargeted synthesis & No & 16.4 & 37.0 & 61.6 & 9.0 & 31.4 & 67.1 \\
Qwen3.8-27B w/ \method & No & \textbf{18.9} & 38.2 & \textbf{65.0} & \textbf{12.6} & \textbf{35.7} & 67.0 \\
\midrule
Qwen3.5-9B w/ \method + oracle history & No & 26.0 & 48.8 & 64.5 & 18.6 & 42.3 & 64.8 \\
Qwen3.8-27B w/ \method + oracle history & No & 27.2 & 50.7 & 65.8 & 20.3 & 45.1 & 66.5 \\
\bottomrule
\end{tabular}}
}
\caption{Visual Planning for Assistance on COIN (VLaMP test split; 1,149 / 709 windows at $T{=}3$ / $4$). Untargeted synthesis: the same pipeline with an untrained proposer. Prior-work numbers are from \citet{islam2024vidassist}. ``+ oracle history'': the gold list of completed steps is given as text; these rows are excluded from the marks. Best in bold, second underlined.}
\label{tab:vpa_coin}
\end{minipage}
\hfill
\begin{minipage}[t]{0.49\textwidth}
\vspace{0pt}
\small
\centering
{
\setlength{\tabcolsep}{4pt}
\resizebox{\linewidth}{!}{%
\begin{tabular}{l c ccc ccc}
\toprule
\multirow{2}{*}{\textbf{Method}} & \multirow{2}{*}{\textbf{\makecell{Trained on\\Official Data}}} & \multicolumn{3}{c}{\textbf{T=3}} & \multicolumn{3}{c}{\textbf{T=4}} \\
\cmidrule(lr){3-5} \cmidrule(lr){6-8}
 & & \textbf{SR} & \textbf{mAcc} & \textbf{mIoU} & \textbf{SR} & \textbf{mAcc} & \textbf{mIoU} \\
\midrule
Most Probable & Yes & 1.7 & 6.1 & 9.9 & 1.3 & 5.5 & 13.9 \\
Most Probable w/ goal & Yes & 2.4 & 8.9 & 15.5 & 1.5 & 7.9 & 20.5 \\
DDN\tabcite{chang2020procedure} & Yes & 6.8 & 25.8 & 35.2 & 3.6 & 24.1 & 37.0 \\
LTA\tabcite{grauman2022ego4d} & Yes & 2.4 & 24.0 & 35.2 & 1.2 & 21.7 & 36.8 \\
VLaMP\tabcite{patel2023vlamp} & Yes & \textbf{10.3} & \textbf{35.3} & 44.0 & 4.4 & \textbf{31.7} & 43.4 \\
\midrule
LLM Baseline\tabcite{touvron2023llama} & No & 4.6 & 29.7 & 35.6 & 1.1 & 22.2 & 41.3 \\
LLM Agent Baseline\tabcite{huang2022language} & No & 5.8 & 31.3 & 39.6 & 2.1 & 24.7 & 44.2 \\

\midrule
Qwen3.5-9B (Base) & No & 5.0 & 25.1 & 39.4 & 2.5 & 24.4 & 42.5 \\
Qwen3.5-9B untargeted synthesis  & No & 7.8 & 30.5 & 44.9 & 4.1 & 28.7 & 46.9 \\
Qwen3.5-9B w/ \method  & No & 8.6 & 30.7 & 46.0 & 5.0 & 29.1 & 48.7 \\
\midrule
Qwen3.8-27B (Base) & No & 5.9 & 26.0 & 40.7 & 3.3 & 26.2 & 45.3 \\
Qwen3.8-27B untargeted synthesis & No & 9.0 & 31.1 & \underline{46.1} & \underline{5.1} & 30.2 & \underline{48.8} \\
Qwen3.8-27B w/ \method & No & \underline{9.5} & \underline{31.4} & \textbf{47.2} & \textbf{6.1} & \underline{30.5} & \textbf{50.3} \\
\bottomrule
\end{tabular}}
}
\caption{Visual Planning for Assistance on CrossTask (VLaMP test split); notation as in Table~\ref{tab:vpa_coin}. Best in bold, second underlined.}
\label{tab:vpa_crosstask}
\end{minipage}

\end{table*}
\subsection{Comparison with baselines}
\label{sec:main}
\label{sec:worldprediction}
\label{sec:coin}
\label{sec:crosstask}
\label{sec:visgym}
\label{sec:calvin}
Tables~\ref{tab:worldprediction_main}--\ref{tab:calvin} give the results on WorldPrediction, COIN, CrossTask, VisGym and CALVIN.

\paragraph{\method outperforms strong baselines without training on annotated data.}
The trained Qwen3.5-9B scores 62.2 on the WM subset of WorldPrediction (Table~\ref{tab:worldprediction_main}), above the best closed-source model reported on the benchmark, Gemini-2.0 (55.6), and Qwen2.5-VL-72B (57.0), a model eight times its size, and on VisGym it scores 29.8 on easy and 13.4 on hard, above the reported GPT-5 result (26.4 and 12.6; Table~\ref{tab:visgym}). On COIN (Table~\ref{tab:vpa_coin}), Qwen3.8-27B w/ \method reaches 18.9 SR at $T{=}3$ and 12.6 at $T{=}4$, above VLaMP (18.3 and 9.0), which is trained on COIN's annotated videos. On CrossTask (Table~\ref{tab:vpa_crosstask}) it leads at $T{=}4$ (6.1 vs.\ 4.4).

\begin{table}[t]
\centering
\small
\setlength{\tabcolsep}{6pt}
\renewcommand{\arraystretch}{0.9}
\begin{tabular}{l cc}
\toprule
\multirow{2}{*}{\textbf{Method}} & \multicolumn{2}{c}{\textbf{All environments (17)}} \\
\cmidrule(lr){2-3}
 & \textbf{Easy} & \textbf{Hard} \\
\midrule
GPT-5$^\ddagger$ & 26.4 & 12.6 \\
Gemini 2.5 Pro$^\ddagger$ & 26.8 & 9.5 \\
Grok 4 Fast$^\ddagger$ & 12.3 & 4.6 \\
Qwen3-VL-235B$^\ddagger$ & 13.8 & 3.0 \\
GLM-4.5V$^\ddagger$ & 11.2 & 2.8 \\
Claude Sonnet 4$^\ddagger$ & 10.5 & 2.9 \\
Llama 4 Maverick$^\ddagger$ & 9.6 & 2.6 \\
\midrule
Qwen3.5-9B (Base) & 11.1 & 2.3 \\
Qwen3.5-9B untargeted synthesis & 15.3 & 5.2 \\
Qwen3.5-9B w/ \method & \underline{29.8} & \underline{13.4} \\
\midrule
Qwen3.8-27B (Base) & 18.0 & 6.4 \\
Qwen3.8-27B untargeted synthesis & 24.0 & 10.4 \\
Qwen3.8-27B w/ \method & \textbf{36.7} & \textbf{21.2} \\
\bottomrule
\end{tabular}
\caption{Mean success rate (\%) over all 17 VisGym~\citep{wang2026visgym} environments, run with the benchmark's multi-turn harness. $^\ddagger$: from the benchmark paper. Per-environment values in Table~\ref{tab:visgym_all}. Best in bold, second underlined.}
\label{tab:visgym}
\end{table}

\paragraph{Synthesized data matters more than model size.}
Both backbones improve on all five datasets, and synthesized tasks help more than a larger model. Comparing the Base rows of the tables, tripling the size from 9B to 27B changes little: $+4.6$ on WM, $+6.9$ on VisGym easy and $-2.6$ SR on CALVIN at $T{=}1$. Training the 9B on synthesized tasks changes much more ($+15.5$, $+18.7$ and $+25.4$), and the trained 9B is above the untrained 27B in every table.

\subsection{Targeted vs.\ untargeted synthesis}
\label{sec:untargeted}
\paragraph{\method outperforms untargeted synthesis.}
Untargeted synthesis is the same pipeline with the untrained proposer. The planner trained on targeted data is ahead of it in every accuracy and SR comparison of Tables~\ref{tab:worldprediction_main}--\ref{tab:calvin}, for both backbones. In closed loop on CALVIN it is ahead for the 9B and behind for the 27B (Avg.\ Len 3.11 vs.\ 3.17). The gain in SR (accuracy on WorldPrediction) averages 6.3 points for Qwen3.5-9B and 6.8 points for Qwen3.8-27B over the five datasets and their subsets.

\begin{figure}[t]
\centering
\includegraphics[width=0.92\linewidth]{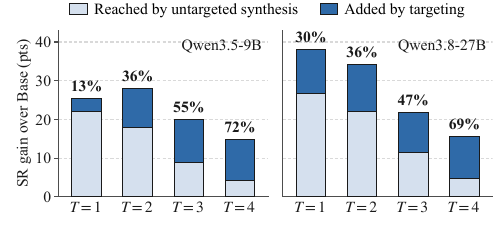}
\caption{Gain in SR over Base on CALVIN, split into the part that untargeted synthesis reaches and the part added by targeting. The numbers above the bars give the share of targeting, which grows with the horizon $T$.}
\label{fig:targeting_share}
\end{figure}
\paragraph{Targeting matters most at long horizons.}
We split the gain of \method over Base into two parts: the gain that untargeted synthesis already achieves over Base, and the further gain of \method over untargeted synthesis, which comes from targeting. The share of targeting is the second part divided by the total. On CALVIN (Table~\ref{tab:calvin}), the gain grows with the horizon in relative terms: SR doubles at $T{=}1$ (22.9 to 48.3) and rises more than thirty-fold at $T{=}4$ (0.4 to 15.2). The share of targeting in this gain rises from 13\% at $T{=}1$ to 72\% at $T{=}4$ for the 9B and from 30\% to 69\% for the 27B (Figure~\ref{fig:targeting_share}); on VisGym (Table~\ref{tab:visgym}) it is about three quarters. At the longest horizons untargeted data can even hurt: it lowers the 27B from 11.7 to 9.0 on COIN at $T{=}4$ (Table~\ref{tab:vpa_coin}) and the 9B from 41.4 to 39.5 on PP (Table~\ref{tab:worldprediction_main}), where the targeted planners improve.

\paragraph{Stage~1 steers the data toward harder, on-distribution tasks.}
We next examine what stage~1 changes in the proposed tasks (full analysis in Appendix~\ref{app:synth_stats}). During training, the proposer learns to write tasks that the planner finds harder, without giving up solvability. On WorldPrediction, the planner's loss on a task drafted with the trained adapter is 0.29 higher than on the task drafted from the same prompt without it, at a feasibility of 0.96. On CrossTask, let $\ell$ be the planner's loss that 90\% of the tasks proposed at the start of stage~1 stay below. At the end of stage~1, 24\% of the proposed tasks have a loss above $\ell$ (11\% at the start), more than twice as many, while the judge's feasibility probability stays at 0.94 and 0.93. At the same volume, the targeted data teaches more: on COIN, where the targeted and the untargeted training sets both have 2,040 rows, untargeted data adds 1.2 SR to the 9B planner at $T{=}3$ and targeted data 5.3, and the targeted planner leads in SR or accuracy in every table.

\begin{table*}[t]
\centering
\small
\setlength{\tabcolsep}{2.5pt}
\renewcommand{\arraystretch}{0.92}
\begin{tabular}{l l c ccc ccc ccc cc}
\toprule
\multirow{2}{*}{\textbf{Model}} & \multirow{2}{*}{\textbf{Method}} & \textbf{T=1} & \multicolumn{3}{c}{\textbf{T=2}} & \multicolumn{3}{c}{\textbf{T=3}} & \multicolumn{3}{c}{\textbf{T=4}} & \multicolumn{2}{c}{\textbf{Closed loop}} \\
\cmidrule(lr){3-3}\cmidrule(lr){4-6}\cmidrule(lr){7-9}\cmidrule(lr){10-12}\cmidrule(lr){13-14}
 & & \textbf{SR} & \textbf{SR} & \textbf{mAcc} & \textbf{mIoU} & \textbf{SR} & \textbf{mAcc} & \textbf{mIoU} & \textbf{SR} & \textbf{mAcc} & \textbf{mIoU} & \textbf{Avg. Len} & \textbf{Goal Attr.} \\
\midrule
-- & Random feasible instructions & -- & -- & -- & -- & -- & -- & -- & -- & -- & -- & 1.24 & 50.4 \\
-- & Gold instructions & -- & -- & -- & -- & -- & -- & -- & -- & -- & -- & 4.12 & 90.5 \\
\midrule
Qwen3.5-9B & Base & 22.9 & 3.9 & 17.1 & 25.1 & 0.9 & 15.1 & 30.8 & 0.4 & 15.2 & 38.8 & 0.98 & 64.4 \\
Qwen3.5-9B & Real annotations & 24.7 & 6.0 & 15.2 & 20.5 & 1.2 & 11.5 & 19.8 & 0.0 & 9.8 & 20.4 & 1.09 & 59.3 \\
Qwen3.5-9B & Untargeted synthesis & 44.9 & 21.9 & 35.7 & 45.2 & 9.9 & 26.7 & 48.6 & 4.6 & 21.2 & 50.0 & 2.62 & 77.9 \\
Qwen3.5-9B & w/ \method & \underline{48.3} & \underline{31.9} & \underline{43.4} & \underline{56.1} & \underline{20.9} & \textbf{37.9} & \underline{61.8} & \underline{15.2} & \textbf{35.1} & \underline{71.1} & 2.75 & 78.0 \\
\midrule
Qwen3.8-27B & Base & 20.3 & 2.9 & 10.0 & 13.8 & 1.2 & 14.9 & 31.3 & 0.0 & 7.6 & 20.6 & 1.07 & 62.9 \\
Qwen3.8-27B & Untargeted synthesis & 46.9 & 24.9 & 35.4 & 48.5 & 12.6 & 27.2 & 52.2 & 4.8 & 21.4 & 53.8 & \textbf{3.17} & \textbf{82.5} \\
Qwen3.8-27B & w/ \method & \textbf{58.3} & \textbf{37.1} & \textbf{46.8} & \textbf{58.3} & \textbf{22.9} & \underline{37.3} & \textbf{63.1} & \textbf{15.7} & \underline{32.3} & \textbf{72.9} & \underline{3.11} & \underline{80.4} \\
\midrule
Qwen3.5-9B & w/ \method+ oracle history & 60.1 & 38.3 & 49.3 & 60.5 & 23.9 & 40.6 & 65.1 & 14.1 & 35.3 & 73.0 & 3.23 & 82.2 \\
Qwen3.8-27B & w/ \method+ oracle history & 65.4 & 44.2 & 53.6 & 63.5 & 27.5 & 42.7 & 67.0 & 17.0 & 35.1 & 74.5 & 3.30 & 81.7 \\
\bottomrule
\end{tabular}
\caption{Robot manipulation on CALVIN~\cite{mees2022calvin} (D$\rightarrow$D). SR, mAcc and mIoU (\%) score the next $T$ planned instructions. In closed loop, a pretrained policy executes the planner's instructions: Avg.\ Len is the number of steps completed in a row and Goal Attr.\ the share (\%) of goal attributes reached (Appendix~\ref{app:calvin_closed_loop}). Best in bold, second underlined; the reference rows (no planner, oracle history) are not marked.}
\label{tab:calvin}
\end{table*}


\section{Ablation and Analysis}
\label{sec:discussion}
This section answers RQ3 in three steps. We first ablate the components of the framework, the stage-1 rewards and the synthesized data (Section~\ref{sec:ablation}). We then measure how the planner scales with the amount of data and the number of co-evolution rounds (Section~\ref{sec:scaling}). Finally, we examine what still limits the planner (Section~\ref{sec:oracle}). The reward ablation and the scaling study are run on CALVIN, and the synthesized data is ablated on COIN.

\subsection{Component ablation}
\label{sec:ablation}

\begin{table}[t]
\centering
\small
\setlength{\tabcolsep}{3.5pt}
\renewcommand{\arraystretch}{0.92}
\resizebox{\columnwidth}{!}{%
\begin{tabular}{@{}l cccc cc@{}}
\toprule
\multirow{2}{*}{\textbf{Stage-1 reward}} & \multicolumn{4}{c}{\textbf{SR}} & \multicolumn{2}{c}{\textbf{Closed loop}} \\
\cmidrule(lr){2-5}\cmidrule(lr){6-7}
 & \textbf{T=1} & \textbf{T=2} & \textbf{T=3} & \textbf{T=4} & \textbf{Avg. Len} & \textbf{Goal Attr.} \\
\midrule
Full reward & 47.9 & 24.7 & 14.1 & 6.5 & 2.42 & 74.7 \\
w/o state-aware reward & 43.6 & 22.1 & 11.6 & 3.9 & 2.53 & 76.9 \\
w/o difficulty anchor & 42.2 & 22.3 & 10.9 & 4.1 & 2.80 & 78.7 \\
w/o novelty reward & 46.5 & 22.9 & 13.9 & 8.9 & 2.45 & 75.1 \\
w/o feasibility reward & 46.0 & 24.5 & 13.3 & 6.1 & 2.39 & 74.7 \\
w/o duplicate penalty & 40.1 & 17.0 & 9.1 & 4.1 & 2.24 & 74.8 \\
\bottomrule
\end{tabular}}
\caption{Stage-1 reward terms on CALVIN with Qwen3.5-9B (10,000 synthesized rows each; notation as in Table~\ref{tab:calvin}). The full reward is Eq.~\ref{eq:reward}.}
\label{tab:calvin_reward_terms}
\end{table}

\paragraph{Stage-1 rewards.}
Table~\ref{tab:calvin_reward_terms} removes one reward term at a time on CALVIN and keeps the rest of the pipeline fixed. Each term changes which tasks the proposer writes, and the planner inherits the change.
Without the state-aware reward, the proposer shifts to actions that do not depend on earlier steps, such as moving the sliding door (43\% of its tasks open this way, 2\% with the full reward), and SR is lower at every horizon (43.6 vs.\ 47.9 at $T{=}1$). Without the difficulty anchor, SR falls to 42.2 at $T{=}1$. Without the duplicate penalty, the proposer repeats itself (only 63\% of its accepted tasks are distinct, against 82\% with the full reward), and SR drops the most (40.1 at $T{=}1$). The novelty and feasibility rewards matter least (SR within 2.4 points of the full reward): the duplicate penalty already pushes for varied tasks, and the environment discards infeasible tasks before stage~2.

\paragraph{Synthesized data.}
The components of the synthesized data are ablated on COIN at $T{=}3$ (Appendix~\ref{app:components}); each variant regenerates the training data from the same proposed clips with one component removed. Replacing the Thought-Action-State targets by plain action lists, so that the planner no longer writes the state after each action, lowers SR to 15.1. Keeping every example but replacing the rendered video by a blank image lowers it to 15.4. Each removal loses more than half of the gain over the untrained model (12.9), so the two components are complementary: the State lines teach how each action changes the scene, and the rendered video teaches reading the state from pixels.
\begin{table}[t]
\centering
\small
\setlength{\tabcolsep}{3.5pt}
\renewcommand{\arraystretch}{0.92}
\resizebox{\columnwidth}{!}{%
\begin{tabular}{@{}l cccc cc@{}}
\toprule
\multirow{2}{*}{\textbf{Training data}} & \multicolumn{4}{c}{\textbf{SR}} & \multicolumn{2}{c}{\textbf{Closed loop}} \\
\cmidrule(lr){2-5}\cmidrule(lr){6-7}
 & \textbf{T=1} & \textbf{T=2} & \textbf{T=3} & \textbf{T=4} & \textbf{Avg. Len} & \textbf{Goal Attr.} \\
\midrule
\multicolumn{7}{@{}l}{\textit{Data volume within one round}} \\
1k rows & 33.8 & 13.3 & 5.2 & 1.3 & 1.52 & 66.7 \\
5k rows & 44.7 & 23.2 & 12.5 & 6.1 & 2.28 & 73.3 \\
10k rows (1 round) & 47.9 & 24.7 & 14.1 & 6.5 & 2.42 & 74.7 \\
20k rows & 48.7 & 26.5 & 13.8 & 6.3 & 2.47 & 74.6 \\
\midrule
\multicolumn{7}{@{}l}{\textit{Ours: planner continued from the previous round}} \\
2 rounds (10k rows) & \textbf{52.4} & 30.5 & 17.4 & 10.9 & 2.59 & 74.8 \\
3 rounds (10k rows) & 47.1 & 30.1 & 18.4 & 12.0 & 2.75 & 77.8 \\
4 rounds (10k rows) & 48.3 & \textbf{31.9} & \textbf{20.9} & \textbf{15.2} & 2.75 & 78.0 \\
\midrule
\multicolumn{7}{@{}l}{\textit{Baseline: planner retrained on the rows of all rounds}} \\
2 rounds (20k rows) & 48.9 & 26.4 & 14.9 & 6.7 & 2.58 & 75.8 \\
3 rounds (30k rows) & 49.1 & 28.6 & 16.2 & 9.1 & 2.78 & 78.0 \\
4 rounds (40k rows) & 49.3 & 27.2 & 15.4 & 8.3 & 2.74 & 77.5 \\
\bottomrule
\end{tabular}}
\caption{Scaling on CALVIN with Qwen3.5-9B (notation as in Table~\ref{tab:calvin}). Top: volume of stage-2 data within one round. Middle: co-evolution rounds, where the planner continues from the previous round. Bottom: the planner is retrained from the base model on the rows of all rounds (protocol in Appendix~\ref{app:calvin_scaling}).}
\label{tab:calvin_volume_n}
\label{tab:calvin_rounds}
\end{table}

\subsection{Scaling with data and co-evolution rounds}
\label{sec:scaling}
The planner scales with the amount of synthesized data (Table~\ref{tab:calvin_rounds}). Within one round, SR at $T{=}1$ rises from 33.8 with 1{,}000 rows to 47.9 with 10{,}000, and another 10{,}000 rows from the same proposer add little (48.7). More data helps only when it comes from a new round, in which the proposer is trained again against the updated planner: after four rounds SR reaches 20.9 at $T{=}3$ and 15.2 at $T{=}4$ (14.1 and 6.5 after one round), and the closed-loop Avg.\ Len rises from 2.42 to 2.75. To further check whether adaptive synthesis helps, we add a baseline in which the planner is retrained from the base model on the rows of all rounds. It matches our planner at $T{=}1$ (49.3 vs.\ 48.3 after four rounds) but trails it at $T{=}2$, $3$ and $4$ after every round, by 4.7, 5.5 and 6.9 points after four rounds, and it stops improving after three rounds.

\subsection{Further headroom for the state-aware reward}
\label{sec:oracle}
To find what limits current VPA systems, we give the planner its progress as text in addition to the video (the ``oracle history'' rows of Tables~\ref{tab:vpa_coin} and~\ref{tab:calvin}). With the gold list of completed steps, the untrained 9B rises from 12.9 to 25.0 SR at $T{=}3$ and the trained planner reaches 26.0: a gain of 9 to 12 points across horizons, the largest effect in the paper, in line with earlier reports~\cite{patel2023vlamp,islam2024vidassist,wang2023pdpp}. On CALVIN, the trained 9B planner rises from 48.3 to 60.1 SR at $T{=}1$ and from 2.75 to 3.23 in closed-loop Avg.\ Len. This large gain suggests that there is further room to improve by tracking the state from observations, the skill that the state-aware reward and the Thought-Action-State format target.



\section{Related Work}
\label{sec:related}

\paragraph{Planning and its training environments.}
Procedure planning predicts the steps between a start and a goal state~\cite{chang2020procedure,zhao2022p3iv,wang2023pdpp,niu2024schema,yang2025planllm}; visual planning for assistance (VPA) conditions on the video so far and a textual goal~\cite{patel2023vlamp,islam2024vidassist,videoplan2025,chen2025vlwm}; WorldPrediction~\cite{chen2025worldprediction} asks for the actions between two states. These planners are trained on annotated videos; ours is trained only on synthesized ones.
Embodied planners are commonly trained in hand-built simulators~\cite{puig2018virtualhome,savva2019habitat,shridhar2020alfred,mees2022calvin}, which leave a sim-to-real gap~\cite{tobin2017domain}. Video generation models serve as dynamics models~\cite{du2023unipi,du2023vlp}, as simulators for training policies~\cite{yang2023unisim,bruce2024genie,nvidia2025cosmos}, or as sources of robot training data~\cite{qiu2026vid2wam,zhou2026evowam,song2026sweet}, with a fixed task distribution. We use the generative model as a training-time environment for tasks that target the planner's weaknesses.

\paragraph{Self-generated tasks and self-play.}
Language models improve on data they write themselves~\cite{wang2023selfinstruct,xu2023wizardlm,zelikman2022star,chen2024spin}, selected by quality rather than by the learner's errors. Asymmetric self-play and environment design train a proposer on the learner's regret or learnability~\cite{sukhbaatar2018asymmetric,openai2021asymmetric,dennis2020paired,rutherford2024noregrets,zala2024envgen}, as do recent proposer-solver systems~\cite{zhao2025absolutezero,huang2026skillselfplay,tan2026searchmaster,yang2026ancora,xiao2026socraticswe,li2026spatialevo,zhao2026ouroboros}. These settings check each task with an executor, a simulator or an annotated scene; our tasks are checked by rendering and a vision-language judge. Closest to our rewards, SPADE~\cite{liu2026spade} trains one model as both environment designer and solver, whereas we train a separate proposer and planner in alternating stages.

\section{Conclusion}
\label{sec:conclusion}
We presented \method, a two-stage proposer-planner co-evolution framework that adaptively synthesizes training tasks for goal-oriented multimodal planning. In Stage~1, a difficulty-anchor reward and a state-aware reward steer the proposer toward feasible tasks that expose the planner's weaknesses in understanding the world state; in Stage~2, the planner is trained on these tasks in a Thought-Action-State format. Across five datasets in three domains, and without training the planner on annotated data, \method consistently outperforms untargeted synthesis and is competitive with or better than strong baselines, and successive co-evolution rounds further improve long-horizon planning.

\clearpage
\section*{LLM Usage Statement}
We used Claude (Anthropic), mainly through the Claude Code assistant, throughout this work under the authors' direction: to edit text in all sections of the paper, to edit and debug code, and to search for related work. The authors defined the research questions and the method, reviewed all outputs, and take full responsibility for the content. Vision-language and generative models are also components of the proposed method itself (Section~\ref{sec:method}).

{\small
\bibliographystyle{ieeenat_fullname}
\bibliography{section/custom}
}

\clearpage
\setcounter{page}{1}
\maketitlesupplementary


\newcommand{\suppcite}[1]{{\csname @fileswfalse\endcsname\cite{#1}}}

\section{Experimental setup details}
\label{app:setup}
This section gives the full setup behind Section~\ref{sec:setup}.

\paragraph{Environments and models.}
Table~\ref{tab:instantiation} lists, for each benchmark, the proposer, the three parts of the environment (Section~\ref{sec:environment}) and the planner in the results we report. FLUX.2 [klein]\footnote{\url{https://huggingface.co/black-forest-labs/FLUX.2-klein-9b-kv}} is the 9B image model, and MiniMax-H3~\cite{minimax2026h3}\footnote{\url{https://huggingface.co/MiniMaxAI/MiniMax-H3}} runs with an 8-step turbo LoRA\footnote{\url{https://huggingface.co/lightx2v/Minimax-h3-Turbo}} at $512{\times}288$.

\begin{table*}[hbt!]
\centering
\footnotesize
\setlength{\tabcolsep}{4pt}
\begin{tabular}{@{}>{\raggedright\arraybackslash}p{0.10\textwidth} >{\raggedright\arraybackslash}p{0.09\textwidth} >{\raggedright\arraybackslash}p{0.11\textwidth} >{\raggedright\arraybackslash}p{0.37\textwidth} >{\raggedright\arraybackslash}p{0.10\textwidth} >{\raggedright\arraybackslash}p{0.125\textwidth}@{}}
\toprule
\textbf{Benchmark} & \textbf{Proposer} & \textbf{Simulator} & \textbf{Renderer} & \textbf{Judge} & \textbf{Planner} \\
\midrule
World\-Prediction & Qwen3.5-9B & Qwen3.5-9B & FLUX.2 [klein]: a text-to-image render of the initial scene, then one image edit per step; three renders per task. & Qwen3.5-9B & Qwen3.5-9B and Qwen3.8-27B \\
\addlinespace
COIN, CrossTask & Qwen3.5-9B & Qwen3.5-9B & MiniMax-H3 or FLUX.2 [klein] & Qwen3.5-9B & Qwen3.5-9B and Qwen3.8-27B \\
\addlinespace
VisGym  & Qwen3.5-9B & Qwen3.8-27B & A board-rendering program per puzzle family and visual style, written by the Simulator VLM. & Qwen3.5-9B & Qwen3.5-9B and Qwen3.8-27B \\
\addlinespace
CALVIN & Qwen3.5-9B & Qwen3.5-9B & The camera of the benchmark's simulator. & Qwen3.5-9B  & Qwen3.5-9B and Qwen3.8-27B \\
\bottomrule
\end{tabular}
\caption{The proposer, the three parts of the environment (Section~\ref{sec:environment}) and the planner for each benchmark, in the results we report.}
\label{tab:instantiation}
\end{table*}

\paragraph{Hyperparameters.}By default, the judge thresholds of the stage-2 filter (Eq.~\ref{eq:judge_filter}) are $\tau_{\mathrm{feas}}{=}0.9$, $\tau_{\mathrm{hist}}{=}0.7$ and $\tau_{\mathrm{trace}}{=}0.6$. The difficulty anchor (Eq.~\ref{eq:flat_top}) uses $\ell{=}0.3$, $h{=}0.7$ and $\delta{=}0.3$. The reward weights in Eq.~\ref{eq:reward} are $w_d{=}0.6$, $w_s{=}0.4$, $w_f{=}0.2$ and $w_n{=}0.4$, and the KL penalty of GRPO~\cite{shao2024deepseekmath} has weight 0.2. The planners are fine-tuned with LoRA~\suppcite{supp:lora}: for WorldPrediction with rank 16, learning rate $10^{-4}$ with a cosine schedule and ten epochs; for VPA with learning rate $10^{-5}$, three epochs and global batch 24; for VisGym, the Qwen3.5-9B planner on multi-turn conversations with learning rate $10^{-4}$ and one epoch; for CALVIN with learning rate $10^{-4}$ with a cosine schedule, two epochs and global batch 64.

\paragraph{Evaluation datasets.}
WorldPrediction~\cite{chen2025worldprediction} draws its items from COIN, CrossTask, EgoExo4D~\suppcite{supp:egoexo4d}, EPIC-KITCHENS-100~\suppcite{supp:epic100} and IKEA-ASM~\suppcite{supp:ikeaasm} (825 WM and 570 PP items). For VPA, we evaluate on COIN~\cite{tang2019coin} and CrossTask~\cite{zhukov2019crosstask} with the protocol of VLaMP~\cite{patel2023vlamp}: horizons $T\in\{3,4\}$ and a history that is the untrimmed video up to the start of the first predicted step (at most 50\,s), subsampled to 16 frames. For VisGym~\cite{wang2026visgym}, we evaluate on the official test episodes of all 17 environments at each of two difficulty levels, with the official multi-turn harness and environment feedback; an episode succeeds if the task is solved within the harness's step budget, and no synthesized start state coincides with a test start state.

\paragraph{Metrics.}
WorldPrediction is scored by multiple-choice accuracy on the WM and PP subsets. For VPA, the planner's free-text steps are first mapped to the dataset's step vocabulary: each predicted step and each vocabulary label is embedded with Nemotron-3-Embed-8B~\cite{nvidia2026nemotronembed}, and the step is assigned the label with the highest cosine similarity. The mapped sequence $\hat a_{k+1..k+T}$ is then compared with the ground truth $a_{k+1..k+T}$ with the three metrics of VLaMP~\cite{patel2023vlamp}, each averaged over test windows. Success rate (SR) is 1 only if every predicted step matches the ground truth at its position, $\hat a_i=a_i$ for all $i$, and 0 otherwise. Mean accuracy (mAcc) is the fraction of positions $i$ with $\hat a_i=a_i$, so it gives partial credit to plans that are right at some positions. Mean intersection-over-union (mIoU) ignores order and compares the two sets of steps by their intersection over union, so it credits predicting the right steps in the wrong order.

\paragraph{Baselines.}
On WorldPrediction we compare with these baselines: open vision-language models from 9B to 72B parameters (InternVL2.5~\suppcite{supp:internvl25}, Qwen2.5-VL~\cite{bai2025qwen25vl}), Socratic LLMs~\suppcite{supp:socratic} up to 400B parameters that answer from Qwen2.5-VL-72B captions (DeepSeek-R1~\suppcite{supp:deepseekr1}, Llama-3.3, Llama-4 Scout and Maverick), closed-source models (Gemini-2.0, GPT-4o, Claude-3.5-Sonnet) and the OEPP procedural planners of the benchmark~\cite{chen2025worldprediction}, trained on annotated videos of the benchmark's source datasets. On VPA, methods trained on the benchmarks' annotated videos are the Most Probable heuristics, DDN~\cite{chang2020procedure}, LTA~\cite{grauman2022ego4d} and VLaMP~\cite{patel2023vlamp}; methods without such training are the LLM and LLM-agent baselines~\cite{touvron2023llama,huang2022language} and VidAssist~\cite{islam2024vidassist}. The like-for-like references for every ``w/ \method'' row are the same backbone untrained (Base) and the untargeted synthesis row.

\paragraph{Planner loss.}
In our experiments, the planner's loss in Eq.~\ref{eq:task_nll} is averaged over the key tokens of the Thought-Action-State trace. These are the content words: function words such as ``the'', ``a'' and ``an'' are skipped, and each remaining word counts once, so that filler words do not dilute the tokens that decide the step.

\begin{table*}[hbt!]
\centering
\scriptsize
\setlength{\tabcolsep}{2.5pt}
\begin{tabular}{l ccccccccccccccc cc}
\toprule
\textbf{Easy} & \rotatebox{90}{\textbf{Ref.\ dot}} & \rotatebox{90}{\textbf{Count}} & \rotatebox{90}{\textbf{MR 2D}} & \rotatebox{90}{\textbf{Color}} & \rotatebox{90}{\textbf{Match.\ eq.}} & \rotatebox{90}{\textbf{Match.\ rot.}} & \rotatebox{90}{\textbf{Maze 2D}} & \rotatebox{90}{\textbf{Jigsaw}} & \rotatebox{90}{\textbf{Zoom-in}} & \rotatebox{90}{\textbf{Sliding}} & \rotatebox{90}{\textbf{Fetch reach}} & \rotatebox{90}{\textbf{Unshuffle}} & \rotatebox{90}{\textbf{Maze 3D}} & \rotatebox{90}{\textbf{Patch}} & \rotatebox{90}{\textbf{MR 3D obj.}} & \rotatebox{90}{\textbf{MR 3D cube}} & \textbf{Mean} \\
\midrule
GPT-5$^\ddagger$ & 67.1 & 40.0 & 50.0 & \textbf{27.1} & \textbf{77.1} & \textbf{58.6} & 18.6 & 18.6 & 11.4 & \underline{11.4} & 7.1 & \underline{17.1} & 0.0 & 11.4 & \textbf{5.7} & \textbf{1.4} & 26.4 \\
Gemini 2.5 Pro$^\ddagger$ & 71.4 & \underline{51.4} & 50.0 & \underline{24.3} & \underline{48.6} & 31.4 & 28.6 & \underline{27.1} & 30.0 & \textbf{32.9} & 10.0 & 14.3 & 4.3 & 1.4 & 1.4 & \textbf{1.4} & 26.8 \\
Grok 4 Fast$^\ddagger$ & 42.9 & 30.0 & 17.1 & 18.6 & 38.6 & 5.7 & 10.0 & 11.4 & 2.9 & 0.0 & 4.3 & 4.3 & 7.1 & 0.0 & 2.9 & \textbf{1.4} & 12.3 \\
Qwen3-VL-235B$^\ddagger$ & \underline{90.0} & 40.0 & 27.1 & 12.9 & 0.0 & 0.0 & 8.6 & 18.6 & 11.4 & 0.0 & 1.4 & 8.6 & 1.4 & 0.0 & 1.4 & 0.0 & 13.8 \\
GLM-4.5V$^\ddagger$ & 70.0 & 20.0 & 12.9 & 22.9 & 7.1 & 8.6 & 12.9 & 8.6 & 1.4 & 4.3 & 1.4 & 4.3 & 1.4 & 0.0 & 2.9 & 0.0 & 11.2 \\
Claude Sonnet 4$^\ddagger$ & 47.1 & 14.3 & 15.7 & 20.0 & 1.4 & 2.9 & 14.3 & 22.9 & 4.3 & 0.0 & 7.1 & 7.1 & 10.0 & 0.0 & 1.4 & 0.0 & 10.5 \\
Llama 4 Maverick$^\ddagger$ & 44.3 & 37.1 & 20.0 & 12.9 & 1.4 & 2.9 & 0.0 & 8.6 & 5.7 & 0.0 & \underline{12.9} & 5.7 & 0.0 & 1.4 & 0.0 & 0.0 & 9.6 \\
\midrule
Qwen3.5-9B (Base) & 81.4 & 21.4 & 27.1 & 2.9 & 1.4 & 2.9 & 11.4 & 11.4 & 2.9 & 0.0 & 4.3 & 10.0 & 0.0 & 0.0 & 0.0 & 0.0 & 11.1 \\
Qwen3.5-9B untargeted synthesis & 60.0 & 28.6 & 15.7 & 7.1 & 24.3 & 4.3 & \underline{57.1} & 11.4 & 5.7 & 0.0 & \textbf{15.7} & 4.3 & 0.0 & 10.0 & 1.4 & 0.0 & 15.3 \\
Qwen3.5-9B w/ \method & 80.0 & 42.9 & \underline{72.9} & 2.9 & 17.1 & 30.0 & 22.9 & \textbf{48.6} & \underline{68.6} & 0.0 & 1.4 & 10.0 & \textbf{74.3} & 4.3 & 0.0 & \textbf{1.4} & \underline{29.8} \\
\midrule
Qwen3.8-27B (Base) & 88.6 & 32.9 & 35.7 & 14.3 & 12.9 & 14.3 & 32.9 & 20.0 & 14.3 & 0.0 & 2.9 & 14.3 & 0.0 & 1.4 & 2.9 & 0.0 & 18.0 \\
Qwen3.8-27B untargeted synthesis & \underline{90.0} & 28.6 & 41.4 & 10.0 & 30.0 & 17.1 & \textbf{74.3} & 17.1 & 21.4 & 0.0 & 11.4 & \textbf{20.0} & 0.0 & \textbf{20.0} & 2.9 & 0.0 & 24.0 \\
Qwen3.8-27B w/ \method & \textbf{91.4} & \textbf{54.3} & \textbf{78.6} & 7.1 & 22.9 & \underline{52.9} & 51.4 & \textbf{48.6} & \textbf{75.7} & 0.0 & 4.3 & 14.3 & \underline{67.1} & \underline{14.3} & \underline{4.3} & 0.0 & \textbf{36.7} \\
\bottomrule
\end{tabular}
\vspace{4pt}
\begin{tabular}{l cccccccccccccc cc}
\toprule
\textbf{Hard} & \rotatebox{90}{\textbf{Count}} & \rotatebox{90}{\textbf{MR 2D}} & \rotatebox{90}{\textbf{Color}} & \rotatebox{90}{\textbf{Match.\ eq.}} & \rotatebox{90}{\textbf{Match.\ rot.}} & \rotatebox{90}{\textbf{Maze 2D}} & \rotatebox{90}{\textbf{Jigsaw}} & \rotatebox{90}{\textbf{Zoom-in}} & \rotatebox{90}{\textbf{Sliding}} & \rotatebox{90}{\textbf{Unshuffle}} & \rotatebox{90}{\textbf{Fetch pick}} & \rotatebox{90}{\textbf{Maze 3D}} & \rotatebox{90}{\textbf{Patch}} & \rotatebox{90}{\textbf{MR 3D obj.}} & \rotatebox{90}{\textbf{MR 3D cube}} & \textbf{Mean} \\
\midrule
GPT-5$^\ddagger$ & \underline{24.3} & 30.0 & 17.1 & \textbf{41.4} & \textbf{52.9} & 4.3 & \textbf{1.4} & 4.3 & \underline{4.3} & 0.0 & \textbf{4.3} & 0.0 & \underline{1.4} & \textbf{1.4} & \textbf{1.4} & 12.6 \\
Gemini 2.5 Pro$^\ddagger$ & 20.0 & \underline{40.0} & 11.4 & 1.4 & 22.9 & 10.0 & 0.0 & 14.3 & \textbf{12.9} & \textbf{5.7} & \underline{2.9} & 0.0 & 0.0 & \textbf{1.4} & 0.0 & 9.5 \\
Grok 4 Fast$^\ddagger$ & 10.0 & 8.6 & 7.1 & \underline{17.1} & 1.4 & 7.1 & \textbf{1.4} & 2.9 & 0.0 & \underline{2.9} & \textbf{4.3} & 5.7 & 0.0 & 0.0 & 0.0 & 4.6 \\
Qwen3-VL-235B$^\ddagger$ & 14.3 & 10.0 & 8.6 & 0.0 & 0.0 & 2.9 & 0.0 & 2.9 & 0.0 & 0.0 & \textbf{4.3} & 0.0 & 0.0 & \textbf{1.4} & 0.0 & 3.0 \\
GLM-4.5V$^\ddagger$ & 14.3 & 4.3 & 4.3 & 0.0 & 2.9 & 4.3 & 0.0 & 2.9 & 1.4 & 0.0 & \textbf{4.3} & 2.9 & 0.0 & 0.0 & 0.0 & 2.8 \\
Claude Sonnet 4$^\ddagger$ & 1.4 & 5.7 & 17.1 & 0.0 & 0.0 & 7.1 & 0.0 & 2.9 & 0.0 & 0.0 & \textbf{4.3} & 2.9 & 0.0 & \textbf{1.4} & 0.0 & 2.9 \\
Llama 4 Maverick$^\ddagger$ & 10.0 & 10.0 & 8.6 & 0.0 & 1.4 & 0.0 & 0.0 & 2.9 & 0.0 & 1.4 & \textbf{4.3} & 0.0 & 0.0 & 0.0 & 0.0 & 2.6 \\
\midrule
Qwen3.5-9B (Base) & 5.7 & 11.4 & 8.6 & 0.0 & 1.4 & 2.9 & 0.0 & 2.9 & 0.0 & 0.0 & 1.4 & 0.0 & 0.0 & 0.0 & 0.0 & 2.3 \\
Qwen3.5-9B untargeted synthesis & 10.0 & 11.4 & 12.9 & 5.7 & 0.0 & \underline{22.9} & 0.0 & 5.7 & 0.0 & \underline{2.9} & \textbf{4.3} & 1.4 & \underline{1.4} & 0.0 & 0.0 & 5.2 \\
Qwen3.5-9B w/ \method & 12.9 & 34.3 & 15.7 & 0.0 & 17.1 & 12.9 & 0.0 & \underline{48.6} & 0.0 & \textbf{5.7} & \textbf{4.3} & \underline{50.0} & 0.0 & 0.0 & 0.0 & \underline{13.4} \\
\midrule
Qwen3.8-27B (Base) & 12.9 & 21.4 & \underline{24.3} & 0.0 & 5.7 & 17.1 & 0.0 & 8.6 & 0.0 & 0.0 & \textbf{4.3} & 0.0 & 0.0 & 0.0 & \textbf{1.4} & 6.4 \\
Qwen3.8-27B untargeted synthesis & 2.9 & 24.3 & \textbf{31.4} & 7.1 & 5.7 & \textbf{67.1} & 0.0 & 8.6 & 0.0 & 1.4 & \textbf{4.3} & 0.0 & \textbf{2.9} & 0.0 & 0.0 & 10.4 \\
Qwen3.8-27B w/ \method & \textbf{28.6} & \textbf{70.0} & 22.9 & 1.4 & \underline{40.0} & 21.4 & 0.0 & \textbf{70.0} & 0.0 & \underline{2.9} & \textbf{4.3} & \textbf{54.3} & \textbf{2.9} & 0.0 & 0.0 & \textbf{21.2} \\
\bottomrule
\end{tabular}
\caption{Per-environment success rate (\%) behind Table~\ref{tab:visgym}: all 17 VisGym environments, easy (top) and hard (bottom; referring dot pointing and Fetch reach have no hard split, Fetch pick-and-place no easy split). $^\ddagger$: from Figure~4 of the benchmark paper~\cite{wang2026visgym}. Best in bold, second underlined.}
\label{tab:visgym_all}
\end{table*}

\section{Ablations on COIN}
\label{app:coin_ablation}
Table~\ref{tab:coin_ablation} ablates the renderer, the number of rounds, the stage-1 reward and the target format on COIN, with Qwen3.5-9B as proposer and planner and the default hyperparameters of Section~\ref{app:setup}. 
\begin{table}[hbt!]
\centering
{
\small
\setlength{\tabcolsep}{2pt}
\begin{tabular}{l ccc ccc}
\toprule
\multirow{2}{*}{\textbf{Setting}} & \multicolumn{3}{c}{\textbf{T=3}} & \multicolumn{3}{c}{\textbf{T=4}} \\
\cmidrule(lr){2-4} \cmidrule(lr){5-7}
 & \textbf{SR} & \textbf{mAcc} & \textbf{mIoU} & \textbf{SR} & \textbf{mAcc} & \textbf{mIoU} \\
\midrule
\multicolumn{7}{l}{\textit{Renderer (1 round)}} \\
FLUX.2 (key frames) & 16.8 & 37.8 & 65.3 & 11.5 & 34.4 & 68.4 \\
MiniMax-H3 (video) & 17.0 & 38.5 & 64.9 & 11.8 & 34.7 & 68.0 \\
\midrule
\multicolumn{7}{l}{\textit{Renderer (2 rounds)}} \\
FLUX.2 (key frames) & 18.8 & 40.0 & 66.0 & 12.4 & 35.2 & 69.3 \\
MiniMax-H3 (video) & 18.2 & 38.3 & 63.9 & 12.4 & 33.9 & 65.6 \\
\midrule
\multicolumn{7}{l}{\textit{Stage-1 reward (1 round)}} \\
Full reward & 16.8 & 37.8 & 65.3 & 11.5 & 34.4 & 68.4 \\
\quad w/o difficulty & 16.4 & 37.8 & 65.1 & 11.1 & 33.4 & 67.6 \\
\quad w/o state-aware & 15.3 & 36.8 & 64.8 & 11.3 & 33.4 & 67.3 \\
\quad w/o feasibility & 16.3 & 37.8 & 65.1 & 11.3 & 33.0 & 67.2 \\
\quad w/o novelty & 15.9 & 37.1 & 64.9 & 10.9 & 33.1 & 67.3 \\
\midrule
\multicolumn{7}{l}{\textit{Target format (1 round)}} \\
w/o T-A-S targets & 14.8 & 34.8 & 64.5 & 10.2 & 33.7 & 71.3 \\
\bottomrule
\end{tabular}
}
\caption{Ablations on COIN with Qwen3.5-9B (VLaMP protocol). Each row of the one-round blocks is the mean over six planner seeds (three for MiniMax-H3). In the stage-1 reward block, one term of the reward (Eq.~\ref{eq:reward}) is removed at a time. In the last block, the planner is trained on the rows of the full-reward setting with plain action lists as targets (T-A-S: Thought-Action-State).}
\label{tab:coin_ablation}
\end{table}

\paragraph{Renderer.}
A text-to-video model such as MiniMax-H3 renders each history as one video clip. Video generation is expensive, while the planner reads only 16 frames sampled uniformly from the clip. We therefore add a second, lighter renderer: FLUX.2 [klein] renders the initial scene and then, for each completed step, edits it into a mid-action image and an end-state image. These key frames are arranged into 16 frames, so the planner receives the same number of frames from both renderers. The first two rows render the same tasks with both renderers, those of a single round of the full-reward setting. Averaged over planner seeds, the two planners are within 0.8 points of each other on every metric (16.8 and 17.0 SR at $T{=}3$, 11.5 and 11.8 at $T{=}4$). The choice of renderer thus has little effect on the planner.

\paragraph{Reward terms.}
Each term of Eq.~\ref{eq:reward} is removed in turn by setting its weight to zero in stage~1, and every setting runs a single round with FLUX.2 [klein] as the renderer. Averaged over six planner seeds, the full reward gives the highest SR at both horizons (16.8 at $T{=}3$, against 15.3 to 16.4, and 11.5 at $T{=}4$, against 10.9 to 11.3) and the highest mIoU at both horizons; mAcc at $T{=}3$ is level with the settings without the difficulty or the feasibility term. At $T{=}3$, every seed without the state-aware or the novelty term is below the lowest seed of the full reward, while the seeds of the other two settings overlap with it.

\paragraph{Target format.}
The last row keeps the training rows of the full-reward setting and replaces each Thought-Action-State target by the plain list of its actions, so that the planner writes no Thought and no State line, in training or at test time. Averaged over six planner seeds, SR falls from 16.8 to 14.8 at $T{=}3$ and from 11.5 to 10.2 at $T{=}4$, below every reward setting, and mAcc falls at both horizons. The seeds do not overlap: SR is 14.5 to 15.1 without the format and 16.5 to 17.6 with it at $T{=}3$, and 9.9 to 10.4 against 10.7 to 12.3 at $T{=}4$. Table~\ref{tab:vpa_ablation} gives the same removal on the recipe of Table~\ref{tab:vpa_coin}.

\paragraph{Rounds.}
In the second round, the proposer continues from the first round and is rewarded against the round-1 planner, and the planner continues from the round-1 planner on the round-2 rows. With FLUX.2 key frames, two rounds reach 18.8 SR at $T{=}3$, against 16.8 after one, and 12.4 against 11.5 at $T{=}4$.

\section{Synthesized training corpora}
\label{app:synth_stats}
Stage~1 is meant to move the proposer from the tasks it writes by default to the tasks the planner learns from. We follow this at three levels: what the proposer writes while it is trained, how the resulting training corpus differs from untargeted synthesis and from the real annotations, and what each corpus teaches the planner. The untargeted corpus keeps the environment, the judge and the planner's fine-tuning, and replaces the proposer of stage~1 by the untrained one, which writes each example directly.

\subsection{What the proposer writes during training}
\paragraph{During training, the proposer shifts toward tasks the planner finds harder, without giving up solvability.}
On CrossTask, from the first to the last four training steps in the proposer's stage-1 training, the share of proposed tasks whose planner loss on the proposed next steps is above the early 90th percentile (1.21 nats per token) rises from 11\% to 24\%, and the number of completed steps per task from 3.9 to 4.3, while the feasibility judge's probability stays at 0.94 and 0.93. On WorldPrediction, every stage-1 step also draws a task from the untrained proposer for the same demonstrations, so the two proposers are compared in pairs. The proposer in training writes the harder task of the pair, the one with the higher planner loss, in 50.0\% of the pairs in the first ten training steps and in 88.7\% in the last ten, while the feasibility judge's probability on its tasks changes little, from 0.97 to 0.96. Table~\ref{tab:wp_stage1_ablation} gives the loss gap of these pairs and the feasibility: at the end of training, the trained proposer's task has a planner loss 0.29 higher than the task of the untrained proposer, at a feasibility of 0.96, and the planner trained on its data reaches 62.2 on WM. The reward is earned on tasks the planner gets wrong, not by drifting to tasks that cannot be solved.

\paragraph{The proposer learns to write tasks that the simulator can execute.}
On CALVIN the benchmark's simulator executes every proposed task, and a task with a step that cannot be executed is invalid. During stage~1, the share of proposals that pass the simulator rises from 28.7\% in the first ten training steps to 91.9\% in the last ten. The resulting training data differs from untargeted synthesis in the same way: most steps are feasible in our executions, against 53\% of the executions of the untargeted data.

\paragraph{The trained proposer writes more varied tasks.}
In the paired comparison on WorldPrediction, the trained proposer's tasks also become more varied: the Vendi score~\suppcite{supp:vendi} of the plan text, the effective number of distinct plans under the all-mpnet-base-v2 sentence encoder~\suppcite{supp:sbert}, is 24.6 for the untrained proposer and 25.0 for the trained one in the first ten steps, and 21.1 and 29.0 in the last ten. When the training tasks are drawn after stage~1, 7.9\% of the trained proposer's draws are rejected as duplicates of a task drawn before, against 12.6\% of the untrained proposer's.

\subsection{How the targeted corpus differs from untargeted synthesis}
Table~\ref{tab:synth_examples} shows training rows of the two corpora behind Section~\ref{sec:untargeted}: the one written by the untrained proposer (untargeted) and the one written by the proposer trained in stage~1 (ours).
\begin{table*}[t]
\centering
\small
\setlength{\tabcolsep}{4pt}
\begin{tabular}{l l >{\raggedright\arraybackslash}p{0.17\textwidth} >{\raggedright\arraybackslash}p{0.33\textwidth} >{\raggedright\arraybackslash}p{0.30\textwidth}}
\toprule
\textbf{Data} & \textbf{Source} & \textbf{Goal} & \textbf{Completed steps} & \textbf{Next steps} \\
\midrule
\multirow{3}{*}{CrossTask} & Real & Make French Toast & pour egg; add vanilla extract & whisk mixture; top toast \\
 & Untarg. & Make a Hot Cup of Tea & open wrapper; place tea bag; pour water & remove tea leaves; strain tea; add milk; \textit{top toast} \\
 & Ours & Make French Toast & pour egg; add milk; whisk mixture; dip bread in mixture & put bread in pan; flip bread; remove bread from pan \\
\midrule
\multirow{3}{*}{COIN} & Real & Pump Up Bicycle Tire & install the air nozzle & pump up to the tire; remove the air nozzle \\
 & Untarg. & Assemble Bicycle Wheel & insert the axle into the hub & \textit{tighten the spoke nuts; tighten the spoke nuts}; install the tire; inflate the tire \\
 & Ours & Change Bicycle Tire & deflate the tire completely; remove the wheel from the bike frame; locate the puncture on the inner tube; cut out the damaged section of the tube; apply glue to the patch area & insert the patched tube into the tire casing; seat the tire bead onto the metal rim edge; inflate the tire until it is firm \\
\bottomrule
\end{tabular}
\caption{Training examples of each corpus (text fields only; every synthesized row also has its rendered video). Real: a training video's annotation, split into completed and next steps. The untargeted proposer invents its own tasks and reuses dataset labels out of context (\textit{top toast} in a tea task) or repeats a step; the trained proposer writes a dataset task with a longer history in the dataset's step vocabulary (CrossTask) or with more detailed step descriptions (COIN).}
\label{tab:synth_examples}
\end{table*}

\begin{table}[hbt!]
\centering
{
\setlength{\tabcolsep}{4pt}
\begin{tabular}{l c c c}
\toprule
\textbf{Proposer} & \textbf{Loss gap} & \textbf{Feasibility} & \textbf{WM} \\
\midrule
Base planner & -- & -- & 46.7 \\
\midrule
LoRA adapter & $+0.29$ & 0.96 & 62.2 \\
\bottomrule
\end{tabular}
}
\caption{Proposer adapter on the WorldPrediction WM subset (Qwen3.5-9B, one run). Loss gap: the planner's loss on a task drafted with the adapter minus its loss on the task drafted without it, averaged over the last 25 training steps. Feasibility: the judge's feasibility probability on the tasks drafted with the adapter at the end of training. WM: accuracy (\%) of the planner; Base planner: the untrained model.}
\label{tab:wp_stage1_ablation}
\end{table}

\paragraph{On COIN, the targeted rows give the planner more progress to read.}
The targeted rows carry more completed steps (3.5 vs.\ 2.7; 36\% of the untargeted rows have a single completed step and none of the targeted ones), more detailed step descriptions, which name the object and how it is handled (``seat the tire bead onto the metal rim edge'' against ``install the tire''; 7.4 vs.\ 5.8 words per step, and 70.2\% vs.\ 50.2\% of the next steps are distinct), and more step orders that occur in real COIN videos (72.8\% vs.\ 67.9\% of transitions). Since recognizing progress is the planner's bottleneck (Section~\ref{sec:oracle}), longer and more detailed histories are the data that exercises it.

\subsection{What each corpus teaches the planner}
In general, \method achieves better performance than the untargeted-synthesis baseline: with both backbones, the planner trained on the targeted data is ahead in SR on COIN, CrossTask and CALVIN, in accuracy on WorldPrediction and in success rate on VisGym (Tables~\ref{tab:worldprediction_main}--\ref{tab:calvin}).

\section{Synthesized examples}
\label{app:examples}
\begin{figure*}[hbt!]
\centering
\includegraphics[width=\textwidth]{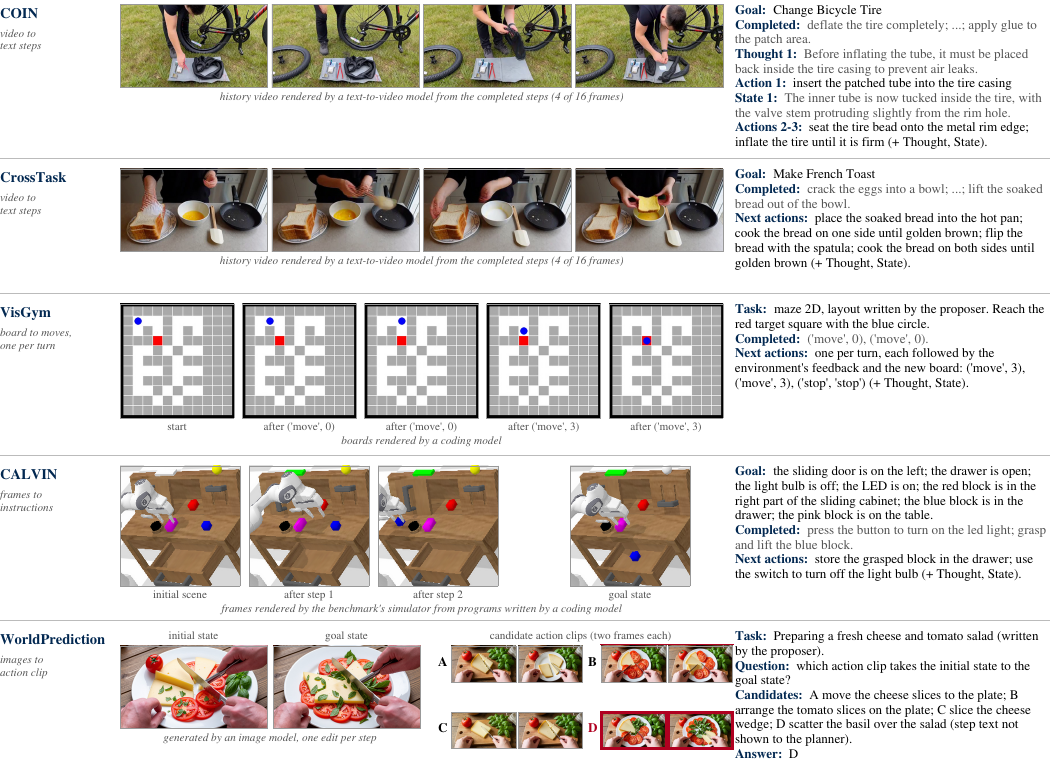}
\caption{One synthesized training example per benchmark, produced by our pipeline. COIN and CrossTask: the rendered history video with the goal and the next steps; the COIN panel shows the Thought-Action-State target of the first step. VisGym: a maze written by the proposer and rendered by the coding model, solved one move per turn. CALVIN: simulator frames of the completed steps, the goal state and the next instructions. WorldPrediction: an initial and a goal image with four candidate action clips (the correct one in red).}
\label{fig:examples}
\end{figure*}

Figure~\ref{fig:examples} shows one synthesized training example for each of the five benchmarks, and Figure~\ref{fig:tas_example} gives one training example in the Thought-Action-State (T-A-S) format in full.

\begin{figure*}[hbt!]
\centering
\small
\fbox{\parbox{0.96\textwidth}{%
\textbf{Input.} \emph{Goal:} Make Strawberry Jam. \emph{Observation:} the rendered video of the completed steps (peel the strawberries and remove stems; cut the strawberries into small pieces; place the strawberries into the pot). \emph{Horizon:} $T{=}3$.\\[4pt]
\textbf{Target.}\\
\textbf{Thought 1:} The fruit needs to be broken down and combined before it can thicken into a jam.\\
\textbf{Action 1:} mash the strawberries with a wooden spoon\\
\textbf{State 1:} The mixture becomes a pulpy, red liquid with visible chunks of fruit breaking apart.\\[2pt]
\textbf{Thought 2:} Sugar must be added to draw out moisture and preserve the fruit while it cooks.\\
\textbf{Action 2:} add sugar to the pot\\
\textbf{State 2:} White granules are poured over the fruit, partially dissolving as they hit the warm surface.\\[2pt]
\textbf{Thought 3:} Continuous agitation is required to prevent burning and ensure an even consistency.\\
\textbf{Action 3:} stir the mixture continuously\\
\textbf{State 3:} The spoon moves in a circular motion, blending the sugar and fruit into a bubbling, thickening sauce.}}
\caption{One synthesized training example in the Thought-Action-State (T-A-S) format: the task of Figure~\ref{fig:pipeline}, as stored in our VPA training set. The planner reads the rendered video and the goal, and is trained to write the trace of the next $T$ steps; at test time only the Action lines are scored.}
\label{fig:tas_example}
\end{figure*}

\section{VisGym: results on each environment}
\label{app:visgym_all}
Table~\ref{tab:visgym_all} gives the per-environment success rates behind the means of Table~\ref{tab:visgym}, for every row of that table, on all 17 VisGym environments. Against the untrained model, the planner gains on ten environments on the easy level (most on maze 3D, zoom-in and mental rotation 2D) and on nine on the hard level, loses on easy referring dot pointing and Fetch reach, and stays at zero on sliding block and 3D object mental rotation. We find that optimal demonstrations alone are not enough: a planner trained only on them looped on invalid moves, while our synthesized data also contains recovery demonstrations, an injected wrong move and the re-plan.

\section{Components of the synthesized data}
\label{app:components}
Table~\ref{tab:vpa_ablation} answers RQ3 on COIN with the controls used to test self-play data synthesis~\cite{zhao2026ouroboros,xiao2026socraticswe}: it removes one component of the pipeline at a time, while maintaining other settings the same. Both removals matter. Replacing the Thought-Action-State targets by plain action lists, so that the planner no longer writes the state after each action, drops the arm to 15.1. Keeping every row and its text but replacing all sixteen history frames by a uniform gray image drops it to $15.4$. Each removal loses more than half of the gain over the untrained model (12.9), so the two components are complementary: the State lines teach how each action changes the scene, and the rendered video teaches reading the state from pixels.
\begin{table}[hbt!]
\centering
{
\small
\setlength{\tabcolsep}{4pt}
\begin{tabular}{l ccc}
\toprule
\textbf{Variant} & \textbf{SR} & \textbf{mAcc} & \textbf{mIoU} \\
\midrule
Base & 12.9 & 33.0 & 61.5 \\
\midrule
Full recipe & \textbf{18.2} & \textbf{38.3} & \textbf{63.9} \\
\quad w/o T-A-S targets & 15.1 & 36.0 & \underline{63.7} \\
\quad w/o video & \underline{15.4} & \underline{36.7} & 63.2 \\
\bottomrule
\end{tabular}
}
\caption{Ablation on COIN ($T{=}3$) with Qwen3.5-9B. Each variant removes one component and retrains on rows regenerated from the same proposed clips; the full recipe is the run of Table~\ref{tab:vpa_coin}; ablation rows are the mean over training seeds (three for w/o T-A-S targets, two for w/o video). Base: the untrained model. T-A-S: Thought-Action-State. w/o video: blank history frames. Best in bold, second underlined.}
\label{tab:vpa_ablation}
\end{table}

Table~\ref{tab:coin_oracle} gives the oracle-history results of \method on COIN for both backbones: each planner receives the gold list of completed steps as text in addition to the video.
\begin{table}[t]
\centering
\small
\setlength{\tabcolsep}{4pt}
\resizebox{\linewidth}{!}{%
\begin{tabular}{@{}l ccc ccc@{}}
\toprule
\multirow{2}{*}{\textbf{Planner}} & \multicolumn{3}{c}{\textbf{T=3}} & \multicolumn{3}{c}{\textbf{T=4}} \\
\cmidrule(lr){2-4} \cmidrule(lr){5-7}
 & \textbf{SR} & \textbf{mAcc} & \textbf{mIoU} & \textbf{SR} & \textbf{mAcc} & \textbf{mIoU} \\
\midrule
Qwen3.5-9B w/ \method & 26.0 & 48.8 & 64.5 & 18.6 & 42.3 & 64.8 \\
Qwen3.8-27B w/ \method & 27.2 & 50.7 & 65.8 & 20.3 & 45.1 & 66.5 \\
\bottomrule
\end{tabular}}
\caption{Oracle history on COIN (VLaMP test split; 1,149 / 709 windows at $T{=}3$ / $4$). Every row receives the gold list of completed steps as text in addition to the video. The Qwen3.5-9B rows are those of Table~\ref{tab:vpa_coin}; }
\label{tab:coin_oracle}
\end{table}

\section{Data volume on CALVIN}
\label{app:calvin_scaling}

\paragraph{Protocol of the rounds in Table~\ref{tab:calvin_rounds}.} Each round synthesizes up to 10,000 rows with a proposer trained against the current planner. In our setting the round-$r$ planner continues from the round-$(r{-}1)$ planner on the new rows of round $r$ and rows replayed from rounds 1 to $r{-}1$: 1,000 uniform replayed rows from previous rounds. The baseline retrains the planner from the base model on the rows of rounds $1..r$.

\begin{figure*}[t]
\centering
\includegraphics[width=\textwidth]{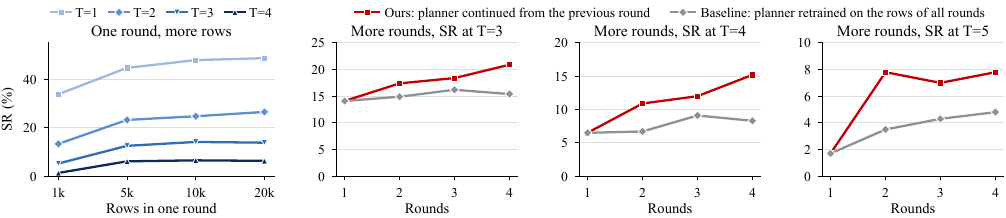}
\caption{Scaling on CALVIN with Qwen3.5-9B. Left: SR at $T{=}1$ to 4 against the number of stage-2 rows within one round. Right: SR at $T{=}3$, 4 and 5 over co-evolution rounds; ours continues the planner from the previous round on 10k rows per round, and the baseline retrains it from the base model on the rows of all rounds (20k to 40k rows). Round 1 is shared. Values from Table~\ref{tab:calvin_rounds} and, for $T{=}5$, Table~\ref{tab:calvin_t5}. }
\label{fig:calvin_scaling}
\end{figure*}

Figure~\ref{fig:calvin_scaling} plots the rows of Table~\ref{tab:calvin_rounds}. Within one round, SR rises up to 10k rows; from 10k to 20k rows it changes by at most 1.8 points. Over the rounds, the planner continued from the previous round is ahead of the retrained planner at $T{=}3$, 4 and 5 in every round after the first, although the retrained planner is trained on more rows (20k to 40k).

\begin{table*}[t]
\centering
\small
\setlength{\tabcolsep}{6pt}
\begin{tabular}{l ccccc c c}
\toprule
\multirow{2}{*}{\textbf{Method}} & \multicolumn{5}{c}{\textbf{Positions completed in a row (\%)}} & \multirow{2}{*}{\textbf{Avg. Len}} & \multirow{2}{*}{\textbf{Goal Attr. (\%)}} \\
\cmidrule(lr){2-6}
 & \textbf{1} & \textbf{2} & \textbf{3} & \textbf{4} & \textbf{5} & & \\
\midrule
\multicolumn{8}{l}{\textit{Policies given the gold instruction at every step (benchmark's count)}} \\
HULC~\cite{mees2022hulc}$^\dagger$ & 82.7 & 64.9 & 50.4 & 38.5 & 28.3 & 2.64 & -- \\
MDT-V~\cite{reuss2024mdt}$^\dagger$ & 93.7 & 84.5 & 74.1 & 64.4 & 55.6 & 3.72 & -- \\
FLOWER~\cite{reuss2025flower}$^\dagger$ & 97.4 & 92.4 & 86.9 & 81.3 & 74.9 & 4.35 & -- \\
ORCHID~\cite{grislain2026orchid}$^\dagger$ & 99.4 & 96.6 & 92.1 & 86.2 & 77.7 & 4.52 & -- \\
FLOWER, our run & 98.2 & 93.0 & 86.1 & 78.8 & 72.4 & 4.29 & 90.5 \\
\midrule
\multicolumn{8}{l}{\textit{FLOWER executing the instructions below (goal-directed count)}} \\
Random feasible instructions & 69.3 & 36.0 & 13.5 & 3.3 & 1.7 & 1.24 & 50.4 \\
Gold instructions & 97.6 & 91.8 & 83.2 & 73.8 & 65.7 & 4.12 & 90.5 \\
\cmidrule(lr){1-8}
Qwen3.5-9B, Base & 69.2 & 24.6 & 2.8 & 0.8 & 0.8 & 0.98 & 64.4 \\
Qwen3.5-9B, Real annotations & 68.2 & 25.6 & 8.4 & 4.3 & 2.8 & 1.09 & 59.3 \\
Qwen3.5-9B, Untargeted synthesis & 93.6 & 71.9 & 45.9 & 28.8 & 21.8 & 2.62 & 77.9 \\
Qwen3.5-9B, w/ \method & \underline{94.0} & 70.8 & 48.5 & 34.6 & 27.4 & 2.75 & 78.0 \\
\cmidrule(lr){1-8}
Qwen3.8-27B, Base & 75.7 & 22.4 & 5.8 & 2.0 & 1.4 & 1.07 & 62.9 \\
Qwen3.8-27B, Untargeted synthesis & 93.5 & \textbf{81.0} & \textbf{64.3} & \textbf{45.0} & \underline{33.3} & \textbf{3.17} & \textbf{82.5} \\
Qwen3.8-27B, w/ \method & \textbf{94.5} & \underline{75.6} & \underline{57.0} & \underline{44.8} & \textbf{39.4} & \underline{3.11} & \underline{80.4} \\
\cmidrule(lr){1-8}
Qwen3.5-9B, w/ \method+ oracle history & 94.6 & 81.4 & 60.4 & 45.2 & 41.6 & 3.23 & 82.2 \\
Qwen3.8-27B, w/ \method+ oracle history & 94.0 & 79.5 & 61.9 & 49.5 & 45.2 & 3.30 & 81.7 \\
\bottomrule
\end{tabular}
\caption{Closed loop on CALVIN (D$\rightarrow$D), the benchmark's 1{,}000 official five-task chains. Top: published D$\rightarrow$D policies and our run of the released FLOWER checkpoint, each given the gold instruction at every step, with the benchmark's count ($\dagger$: from the papers). Bottom: the same FLOWER policy executing gold, random feasible or planner-chosen instructions under the goal-directed count of Appendix~\ref{app:calvin_closed_loop}; the planner rows are those of Table~\ref{tab:calvin}. Goal Attr.: share of the goal's seven attributes that hold when the episode ends. Best planner in bold, second underlined.}
\label{tab:calvin_closed_loop}
\end{table*}

\section{CALVIN at horizon $T{=}5$}
\label{app:calvin_t5}
\begin{figure}[t]
\centering
\includegraphics[width=\linewidth]{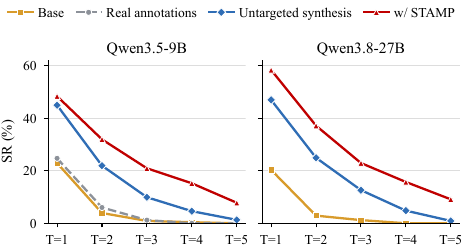}
\caption{SR (\%) on CALVIN by planning horizon $T$ for Qwen3.5-9B (left) and Qwen3.8-27B (right): $T{=}1$ to 4 from Table~\ref{tab:calvin}, $T{=}5$ from Table~\ref{tab:calvin_t5}. The ratio of \method to untargeted synthesis grows with the horizon, from 1.1 at $T{=}1$ to 6.0 at $T{=}5$ with Qwen3.5-9B and from 1.2 to 10.1 with Qwen3.8-27B, while the difference stays between 3.4 and 12.2 points.}
\label{fig:calvin_horizon}
\end{figure}

Table~\ref{tab:calvin_t5} extends Tables~\ref{tab:calvin}, \ref{tab:calvin_reward_terms} and~\ref{tab:calvin_rounds} to $T{=}5$, where the planner sees only the initial frame and the goal and predicts the whole five-task chain. One wrong step fails a chain, so SR is low for every planner, and mAcc and mIoU separate the rows better. The ranking of the main tables holds. For both backbones, \method is ahead of untargeted synthesis and of the base model on all three metrics. The planners of our co-evolution rounds reach 7.0 to 7.8 SR, against 3.5 to 4.8 for the planner retrained on the rows of all rounds. Among the reward terms, removing the state-aware reward or the duplicate penalty lowers mAcc most (20.0 and 18.6, against 24.7 with the full reward).
Figure~\ref{fig:calvin_horizon} plots SR against the horizon for the rows of Table~\ref{tab:calvin}.
\begin{table}[t]
\centering
\small
\setlength{\tabcolsep}{5pt}
\begin{tabular}{@{}l ccc@{}}
\toprule
\textbf{Planner} & \textbf{SR} & \textbf{mAcc} & \textbf{mIoU} \\
\midrule
\multicolumn{4}{@{}l}{\textit{Table~\ref{tab:calvin}}} \\
Qwen3.5-9B (Base) & 0.0 & 13.7 & 44.1 \\
Qwen3.5-9B, real annotations & 0.0 & 10.7 & 24.2 \\
Qwen3.5-9B untargeted synthesis & 1.3 & 18.8 & 49.2 \\
Qwen3.5-9B w/ \method & 7.8 & 31.5 & 79.2 \\
Qwen3.8-27B (Base) & 0.0 & 8.0 & 29.4 \\
Qwen3.8-27B untargeted synthesis & 0.9 & 16.4 & 56.1 \\
Qwen3.8-27B w/ \method & 9.1 & 28.3 & 80.6 \\
\midrule
\multicolumn{4}{@{}l}{\textit{Table~\ref{tab:calvin_reward_terms}: stage-1 reward}} \\
Full reward & 1.7 & 24.7 & 65.7 \\
w/o state-aware reward & 0.9 & 20.0 & 59.5 \\
w/o difficulty anchor & 1.3 & 22.4 & 65.0 \\
w/o feasibility reward & 1.3 & 24.4 & 65.1 \\
w/o duplicate penalty & 1.3 & 18.6 & 61.7 \\
\midrule
\multicolumn{4}{@{}l}{\textit{Table~\ref{tab:calvin_rounds}: data volume within one round}} \\
1k rows & 0.0 & 19.0 & 50.3 \\
5k rows & 3.0 & 25.3 & 65.4 \\
10k rows (1 round) & 1.7 & 24.7 & 65.7 \\
20k rows & 1.3 & 25.7 & 67.1 \\
\midrule
\multicolumn{4}{@{}l}{\textit{Table~\ref{tab:calvin_rounds}: ours, planner continued from the previous round}} \\
2 rounds & 7.8 & 29.7 & 75.0 \\
3 rounds & 7.0 & 29.7 & 79.7 \\
4 rounds & 7.8 & 31.5 & 79.2 \\
\midrule
\multicolumn{4}{@{}l}{\textit{Table~\ref{tab:calvin_rounds}: baseline, retrained on the rows of all rounds}} \\
2 rounds & 3.5 & 26.0 & 71.3 \\
3 rounds & 4.3 & 26.2 & 72.2 \\
4 rounds & 4.8 & 26.2 & 73.5 \\
\bottomrule
\end{tabular}
\caption{CALVIN at horizon $T{=}5$ for the planners of Tables~\ref{tab:calvin}, \ref{tab:calvin_reward_terms} and~\ref{tab:calvin_rounds}: SR, mAcc and mIoU (\%), where the planner predicts the whole chain from the initial frame and the goal.}
\label{tab:calvin_t5}
\end{table}

\section{Ethics statement}
\label{app:ethics}
This work uses public benchmarks under their licenses and generates synthetic videos and images of everyday procedures with open generative models; the generated media depict no real person. The planners studied here are assistive tools for procedural tasks and we see no direct harmful use. Synthetic training data can amplify a generator's biases toward common tasks and settings; our judge (Section~\ref{sec:judges}) is a partial mitigation.

\section{Closed-loop evaluation on CALVIN}
\label{app:calvin_closed_loop}
The closed-loop columns of Table~\ref{tab:calvin} use the long-horizon test set of CALVIN~\cite{mees2022calvin}: the 1{,}000 five-task chains of the official evaluation with their initial scenes in environment D, so that the policy is tested on the distribution of the published D$\rightarrow$D results. The policy is the released D$\rightarrow$D checkpoint of FLOWER~\cite{reuss2025flower}, with at most 360 control steps per instruction as in the benchmark. The planner is called exactly as in the planning evaluation at $T{=}1$: it sees the initial frame, one live frame after each executed instruction and the goal, which is the final state of the gold chain over seven attributes (cabinet door, drawer, light bulb, LED and the three blocks), and names the next instruction.

\emph{Avg.\ Len} is the mean number of chain positions completed in a row, out of five. A position is completed when the task oracle confirms the instructed task and the goal is still reachable in the positions that remain; counting stops at the first failure. \emph{Goal Attr.} is the percentage of the seven goal attributes that match the goal when the episode ends. In the rows with random feasible or gold instructions there is no planner: the policy executes random feasible instructions or the chain's gold instructions. In the oracle-history rows, the completed steps given to the planner as text are the instructions that the task oracle confirmed as completed. These rows and the no-planner rows are references and carry no bold or underlined marks in Table~\ref{tab:calvin}.

Table~\ref{tab:calvin_closed_loop} gives all rates, with published D$\rightarrow$D policies for reference. Those results are not comparable to the planner rows: the published policies receive the gold instruction at every step and are scored by the benchmark's count, which uses the task oracle alone, whereas a planner must choose the instructions from the goal. They serve to place the policy we execute with: under the benchmark's count our run of FLOWER reaches 4.29, close to the published 4.35. The goal-directed count is stricter, because a completed task can still knock a block over or switch a light and leave the goal out of reach. Random feasible instructions reach 1.24 and the untrained planners 0.98 and 1.07, so the count leaves little credit for instructions that do not pursue the goal. With \method the 27B planner reaches 3.11, about three quarters of the gold-instruction value (4.12), and 80.4\% of the goal attributes (90.5\% with gold instructions).

\nocite{du2025himoe,he2025foresight3d,kang2025taksie,liu2024robouniview,mees2023hulc2,wang2026thinkproprio,zhang2024lcd,zhou2023spil}

{\small
\newcounter{suppbibstart}
\setcounter{suppbibstart}{\value{NAT@ctr}}
\renewcommand{\bibsection}{\section*{Additional references}}

}

\end{document}